\documentclass[journal]{IEEEtran}

\usepackage{cite}
\usepackage{amsmath,amssymb,amsfonts}
\usepackage{algorithmic}
\usepackage{graphicx}
\usepackage{adjustbox}
\usepackage{textcomp}
\usepackage{xcolor}
\usepackage{booktabs}
\usepackage{multirow}
\usepackage{array}
\usepackage{url}
\usepackage{microtype}
\usepackage{pgfplots}
\pgfplotsset{compat=1.17}
\usetikzlibrary{positioning,arrows.meta,fit}

\begin{document}

\title{On-Device Adaptation of Whisper to
East African Accented English for an Offline Personal Assistant}

\author{Joseph Walusimbi

\thanks{J. Walusimbi is with the
Department of Electronics and Computer Engineering,
Soroti University, Soroti, Uganda
(e-mail: 2401600068@sun.ac.ug).}}

\maketitle

\begin{abstract}
Speech recognisers trained mostly on Western English make many errors on
East African accented English, and offline phone assistants cannot fix
this with larger models. We adapt English-only Whisper tiny, base and
small models in two steps, first to the accent and then to the
individual user, and run the second step on the phone. On the East
African subset of AfriSpeech-200 (eight accents, 83 unseen test
speakers) we report dataset issues that change conclusions: recordings
duplicated across splits, read-aloud punctuation that the references
omit, and glued words. A LoRA adapter on whisper-small.en lowers word
error rate from 0.279 to 0.169, better than a full fine-tune of whisper-
medium, but raises LibriSpeech error from 0.036 to 0.055; halving the
update before merging removes the forgetting and lowers accented error
to 0.153. For the user, the assistant enrols the voice from five minutes
of read sentences and trains a personal adapter on the device, with a
backward pass written in whisper.cpp's tensor library whose gradients
match PyTorch. On ten held-out speakers this lowers base.en error by 3.4
percent relative on top of the accent model, and from 0.329 to 0.202 on
the stock model for all ten; twelve held-out sentences decide whether
the personal model is used. In a first on-device enrolment, word errors
on those sentences fell from 22 to 10 of 109. A wake-word detector for
the assistant's name makes 0.53 false accepts per hour on held-out East
African speech at 89 percent recall. The models run unchanged in
whisper.cpp after quantisation; on a 2017 phone the adapted tiny.en is
more accurate than stock base.en at half its latency.
\end{abstract}


\section{Introduction}
\label{sec:intro}

\IEEEPARstart{A}{utomatic} speech recognition (ASR) has become accurate enough for
everyday voice interfaces, but its accuracy is unevenly distributed
across speakers. Commercial recognisers make markedly more errors on
some speaker groups than others~\cite{koenecke2020}, and accented
English from Africa is underrepresented in the data that trains them.
AfriSpeech-200~\cite{olatunji2023} quantified this for 120 African
accents and found large error rates even for strong pretrained models.

This matters most where it is hardest to fix. A personal assistant
that sets reminders and alarms must turn speech into an action at the
right time. A mis-heard time word schedules the wrong thing, and a user
in Uganda may have unreliable connectivity, so the recogniser should run
on the phone. On-device deployment limits the model to a few hundred
million parameters at most, which rules out simply using the largest
available model.

We ask how far a small, offline Whisper model~\cite{radford2023} can be
adapted to East African accented English, what that adaptation costs on
general English, how much a few minutes of the user's own voice adds
when the assistant learns it on the phone, and how an assistant should
decide when an adapted model is safe to use. Assistants today arrive
with one recogniser for everyone; ours enrols its user's voice the way
a phone enrols a fingerprint. Our contributions are:
\begin{itemize}
  \item A benchmark of seven Whisper checkpoints sized for phones and
        desktops on the East African subset of AfriSpeech-200: 728 test
        utterances from 83 unseen speakers and eight accents.
  \item Dataset issues that change conclusions: byte-identical
        recordings across splits under different speaker identities,
        read-aloud punctuation that the references omit (worth 5.7--8.1 WER
        points and enough to reorder models), and glued words in about
        84 of 728 references. We describe and apply a cleaned scoring protocol.
  \item LoRA adapters for whisper-tiny.en, base.en and small.en. The
        small.en adapter beats a full fine-tune of whisper-medium, and
        the adapted base.en matches stock small.en once spoken
        punctuation is removed.
  \item A forgetting analysis on LibriSpeech and a training-free
        mitigation: scaling the adapter's update before merging, which
        removes the forgetting and the decoder loops of full-strength
        adapters. It outperforms experience replay at no training cost.
  \item An analysis showing that about half of the raw gain from
        adapting to AfriSpeech is the adapter learning the dataset's
        punctuation convention, and that single decoder loops explain
        most of the seed variance.
  \item A promotion gate for safe adaptation and its use in an
        offline assistant built on whisper.cpp, with uncertainty gating
        of time-critical words and decoder-loop rejection, and
        measurements of the deployed models on a desktop CPU and on a
        2017 Android phone.
  \item On-device personal adaptation: voice enrolment at first run and
        a LoRA trainer that runs in whisper.cpp's tensor library on
        phones and PCs, with a hand-written backward pass verified
        against PyTorch and reproduces the PyTorch result in the app's
        own format and decoding. On ten held-out speakers, five minutes
        of speech improve on the accent model for seven or eight of ten,
        and on the stock model for all ten by almost as much as the
        accent adapter.
  \item A wake-word detector for the assistant's name that runs in the
        same native library, reproduces openWakeWord to $4\times10^{-7}$,
        and skips its network while the room is quiet; and the finding
        that its false accepts on held-out speech came from checkpoint
        selection and from too little accented speech among the
        negatives, not from a lack of regularisation.
\end{itemize}

Section~\ref{sec:related} reviews related work; Section~\ref{sec:data}
describes the data and scoring protocol; Section~\ref{sec:method} the
adaptation, strength scaling, promotion gate, deployment and on-device
personal adaptation;
Section~\ref{sec:experiments} the results; Section~\ref{sec:discussion}
discusses limitations and future work; and Section~\ref{sec:conclusion}
concludes.

\section{Related Work}
\label{sec:related}

\subsection{Accented and African English ASR}

AfriSpeech-200~\cite{olatunji2023} provides 200 hours of read clinical
and general-domain English from speakers of 120 African accents, with
speaker-disjoint official splits, and reports baselines for pretrained
and fine-tuned models. Koenecke et al.~\cite{koenecke2020} showed
that error rates of commercial ASR systems differ substantially between
speaker groups. On the Edinburgh International Accents of English
Corpus of conversational speech, Sanabria et al.~\cite{sanabria2023}
found that the best model, trained on 680,000 hours, reached 19.7\%
average WER, against 2.7\% on US English clean read speech, and every
model performed worse for Indian, Jamaican and Nigerian English
speakers. AfriSpeech-MultiBench~\cite{ashungafac2025}
extends AfriSpeech evaluation to more than 100 African accents and
seven application domains and reports that smaller models fine-tuned on
African English are competitive at lower latency. Common
Voice~\cite{ardila2020} collects crowdsourced read speech with optional
self-reported accent labels. We are not aware of published work that adapts
Whisper specifically to East African or Ugandan accented English for
on-device use.

\subsection{Parameter-Efficient Adaptation}

Adapters~\cite{houlsby2019} and low-rank adaptation (LoRA)~\cite{hu2022}
fine-tune a small number of added parameters while freezing the
pretrained model. LoRA's update can be merged into the base weights, so
the deployed model has the same size and speed as the original, which
suits on-device inference. For Whisper, LoRA has been used to add
languages while limiting interference between them (LoRA-Whisper,
with one LoRA module per language)~\cite{song2024}, and to adapt to
low-resource child speech, where a sparsely shared variant matched
AdaLoRA in domain with fewer trainable parameters and generalised
better out of domain~\cite{liu2024}. We use plain LoRA and study what
these works do not report: the effect on general English, how it
scales down to the model sizes that fit phones, and whether it
survives GGML conversion and quantisation.

\subsection{Forgetting and Weight-Space Interpolation}

Fine-tuning on a narrow domain can degrade performance elsewhere
(catastrophic forgetting). Mitigations include regularisation towards
the original weights~\cite{kirkpatrick2017} and rehearsal of
original-domain data~\cite{rolnick2019}. WiSE-FT~\cite{wortsman2022}
showed that linearly interpolating between pretrained and fine-tuned
weights can improve robustness without loss of in-domain accuracy, and
task arithmetic~\cite{ilharco2023} scales and combines weight
differences. Our strength scaling applies the same idea to a LoRA
update, where it costs a single scalar at merge time.

\subsection{On-Device ASR and Personal Assistants}

Streaming end-to-end models have been deployed on phones~\cite{he2019}.
whisper.cpp~\cite{gerganov_whispercpp} runs Whisper with quantised GGML
weights on CPUs and mobile devices. Personalising ASR to one speaker
can give large gains from little data: Shor et al.~\cite{shor2019}
reported 62\% and 35\% relative WER reductions for speakers with ALS and
for accented speakers, most of it from about five minutes of
speech, and found that fine-tuning a subset of layers often beat
fine-tuning the whole model. Adapt4Me~\cite{pokel2026} lets non-expert
users personalise a recogniser to non-normative speech with low-rank
adaptation, active learning and uncertainty-guided corrections. These
systems train the personal model on a server or a workstation; training
on the device itself has been studied mainly for small vision and
keyword models under tight memory budgets~\cite{lin2022}. We train a
personal LoRA adapter for a full encoder-decoder recogniser on a phone,
in the same runtime that decodes. Spoken
dialogue systems have long used recognition confidence to decide
between accepting, confirming and rejecting an input, and Bohus and
Rudnicky~\cite{bohus2005} analysed how such systems recover from
non-understandings. Our assistant applies the same idea to time words,
where a misrecognition schedules the wrong action.

\section{Data and Scoring Protocol}
\label{sec:data}

\subsection{East African Subset of AfriSpeech-200}

We select the 13 East African accent labels in AfriSpeech-200 (Ateso,
Dholuo, Kikuyu, Kinyarwanda, Kiswahili, Luganda, Luhya, Luo, Meru,
Swahili, and the mixed labels ``Luganda and Kiswahili'', ``Luo,
Swahili'' and ``Swahili, Luganda, Arabic'') and keep utterances of at
most 30~s. Only eight of the labels occur in the test split. We use the official speaker-disjoint
splits. We used a 16~kHz re-encoding of AfriSpeech-200 and checked it
against the official release for all 9,791 East African utterances:
ids, speakers, accents and transcripts are identical, and the audio
matches (correlation $\geq 0.9999$ below 4~kHz). Differences are limited
to the resampler's roll-off above 6~kHz and to seven stale duration
values in the official metadata. Table~\ref{tab:data} summarises the
subset.

\begin{table}[htbp]
  \caption{East African Subset of AfriSpeech-200 (Test Split)}
  \label{tab:data}
  \centering
  \renewcommand{\arraystretch}{1.15}
  \begin{adjustbox}{max width=\columnwidth}\begin{tabular}{lrr}
    \toprule
    \textbf{Accent} & \textbf{Utterances} & \textbf{Speakers} \\
    \midrule
    Swahili     & 519 & 61 \\
    Luhya       &  82 &  1 \\
    Luganda     &  44 & 11 \\
    Kikuyu      &  27 &  2 \\
    Kiswahili   &  16 &  2 \\
    Kinyarwanda &  15 &  4 \\
    Luo         &  15 &  1 \\
    Meru        &  10 &  1 \\
    \midrule
    Total       & 728 & 83 \\
    \bottomrule
  \end{tabular}\end{adjustbox}
  \\[2pt]
  \footnotesize Train: 8,428 utterances after deduplication, 72
  speakers, 13 accent labels, 20.8~h (5,517 clinical, 2,911 general).
  Dev: 554 utterances, 20 speakers, 1.4~h. Test: 1.9~h (370 clinical,
  358 general).
\end{table}

Three test accents (Luhya, Luo, Meru) have a single speaker each, so
results for them describe one speaker rather than an accent. We report
them but draw no accent-level conclusions from groups with fewer than
ten speakers.

\subsection{Duplicated Recordings Across Splits}

Our first adapter was rejected by the promotion gate
(Section~\ref{sec:gate}) because its evaluation contained recordings
that also appeared in training. On inspection, four recordings in the
East African subset occur in two splits each: three in train and test,
one in train and dev. Each pair has the same AfriSpeech audio id,
transcript and byte-identical audio, but different speaker identities
and, in all four cases, different accent labels (Appendix~\ref{app:dups}).
Such duplicates defeat speaker-disjoint splitting and inflate adaptation
gains. We remove the training copies by audio hash, leaving 8,428
training utterances. We checked only the East African subset; other
accents of AfriSpeech-200 may contain similar duplicates.

\subsection{Spoken Punctuation and Glued Words}

Many speakers read punctuation aloud (``comma'', ``full stop''), which
the references omit. Every stock Whisper model is charged insertion
errors for these words, worth 5.7--8.1 WER points, and the effect changes the ranking of
models: with spoken punctuation removed, whisper-large-v3-turbo moves
from third to first (Table~\ref{tab:benchmark}). About 84 of the 728
test references also contain glued words (two words written as one).
We therefore report three scores: raw WER against the official
references; \emph{cleaned} WER, after removing spoken punctuation words
from hypotheses; and WER on the subset of test sentences whose text does
not occur in training (\emph{unseen}). For the cleaned score, the
normalised hypothesis (Section~\ref{sec:experiments}) is searched for
whole-word matches of ``full stop'', ``fullstop'', ``period'',
``comma'', ``coma'', ``colon'', ``semicolon'' (or ``semi colon''),
``question mark'', ``exclamation mark'', ``open'' or ``close'' followed by
``bracket(s)'' or ``quote(s)'', ``hyphen'', ``new line'' and ``new
paragraph'', and each match is deleted. References are left exactly as
published. Because the rule acts on hypotheses only, a reference that
legitimately contains one of these words (for example ``period'' in a
clinical sentence) turns a correct word into a deletion, so the cleaned
score can only be slightly pessimistic; four of the 728 test
references contain a listed word. Glued words in the references are left
uncorrected, so every system pays the same penalty for them. The unseen
subset compares normalised sentence text with every sentence in the
training manifest.

\subsection{General-English Regression Set}

To measure forgetting we use LibriSpeech~\cite{panayotov2015}
test-clean (2,620 utterances), and dev-clean (2,703 utterances) when a
choice must not depend on test data. For replay experiments we draw
training utterances from train-clean-100. The speakers of the three
LibriSpeech subsets are disjoint.

\section{Method}
\label{sec:method}

\subsection{Low-Rank Adaptation of Whisper}

We apply LoRA~\cite{hu2022} to the English-only Whisper models. For a
frozen weight matrix $W_0 \in \mathbb{R}^{d\times k}$, LoRA learns
$B\in\mathbb{R}^{d\times r}$ and $A\in\mathbb{R}^{r\times k}$ with rank
$r \ll \min(d,k)$, and the adapted layer computes
\begin{equation}
  W = W_0 + \frac{\alpha}{r}\,BA .
  \label{eq:lora}
\end{equation}
Our default adapts the attention projections (query, key, value and
output) of every encoder and decoder layer with $r{=}32$, $\alpha{=}64$
and dropout 0.05, which trains 2.8\% of whisper-small.en's parameters.

\subsection{Adapter Strength Scaling}
\label{sec:strength}

Before merging we multiply the update by a strength $s \in [0,1]$:
\begin{equation}
  W(s) = W_0 + s\,\frac{\alpha}{r}\,BA ,
  \label{eq:strength}
\end{equation}
so $s{=}0$ recovers the pretrained model and $s{=}1$ the trained adapter.
This is a weight-space interpolation in the spirit of
WiSE-FT~\cite{wortsman2022}, restricted to the low-rank subspace that
the adapter learned. It needs no training, and the merged model has the
same size and speed as the original. We use a single strength
$s{=}0.5$ for every model size (Section~\ref{sec:forgetting} discusses
how this choice relates to selection on dev data).

\subsection{Promotion Gate}
\label{sec:gate}

An assistant that adapts its recogniser needs a rule for when a new
model may replace the current one. Our gate compares a candidate with
the current model on the same held-out utterances and promotes it only
if all of the following hold:
\begin{enumerate}
  \item both were scored on exactly the same utterances;
  \item no evaluation utterance comes from a training session
        (leakage check against the training manifest);
  \item overall WER falls by at least 5\% relative;
  \item the 95\% confidence interval of the WER change, from a paired
        bootstrap over utterances~\cite{bisani2004} with 2,000
        resamples, lies below zero;
  \item no subgroup (speaker, accent, environment, utterance type,
        device) with at least ten utterances gets worse by more than
        0.02 absolute WER;
  \item WER on a general regression set rises by at most 0.01.
\end{enumerate}
On the phone, personal adapters are decided by a reduced form of this
gate on the user's own check sentences (Section~\ref{sec:personal}).

\subsection{Deployment in an Offline Assistant}
\label{sec:deploy}

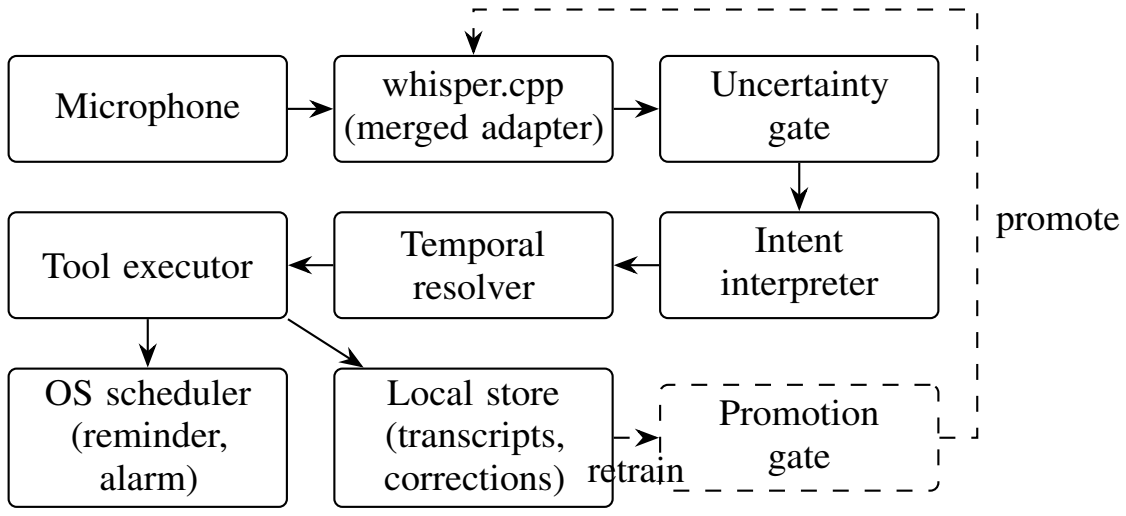
\begin{figure}[htbp]
  \centering
  \begin{tikzpicture}[
      font=\scriptsize, node distance=3.2mm and 3mm,
      box/.style={draw, rounded corners=1.5pt, align=center,
                  minimum height=7mm, inner sep=2pt, text width=17mm},
      side/.style={box, dashed},
      arr/.style={-{Stealth[length=1.6mm]}}]
    \node[box] (mic) {Microphone};
    \node[box, right=of mic] (asr) {whisper.cpp\\(merged adapter)};
    \node[box, right=of asr] (gate) {Uncertainty\\gate};
    \node[box, below=of gate] (int) {Intent\\interpreter};
    \node[box, left=of int] (time) {Temporal\\resolver};
    \node[box, left=of time] (exec) {Tool executor};
    \node[box, below=of exec] (os) {OS scheduler\\(reminder, alarm)};
    \node[box, right=of os] (store) {Local store\\(transcripts, corrections)};
    \node[side, right=of store] (pgate) {Promotion\\gate};
    \draw[arr] (mic) -- (asr);
    \draw[arr] (asr) -- (gate);
    \draw[arr] (gate) -- (int);
    \draw[arr] (int) -- (time);
    \draw[arr] (time) -- (exec);
    \draw[arr] (exec) -- (os);
    \draw[arr] (exec.south east) -- (store);
    \draw[arr, dashed] (store) -- node[below] {retrain} (pgate);
    \draw[arr, dashed] (pgate.east) -- ++(2.5mm,0) |- node[pos=0.25, right] {promote}
      ([yshift=3mm]asr.north) -- (asr.north);
  \end{tikzpicture}
  \caption{The offline assistant and its adaptation loop. Solid arrows:
  one request, entirely on the device. The uncertainty gate rejects
  low-confidence transcripts and decoder loops and reads back doubtful
  time words for confirmation. Dashed: a personal adapter trained on the
  device from the user's voice-setup recordings replaces the deployed
  model only if the gate accepts it (Sections~\ref{sec:gate}
  and~\ref{sec:personal}).}
  \label{fig:pipeline}
\end{figure}

The assistant runs whisper.cpp~\cite{gerganov_whispercpp}. We merge the
scaled adapter into the base model (\ref{eq:strength}) and convert the
result to GGML in f16, and quantised q8\_0 and q5\_1 formats
(Table~\ref{tab:sizes}). Because ASR errors on time words schedule the
wrong action, the assistant gates transcripts on confidence: a
transcript with mean word confidence below 0.35 is rejected (the user
is asked to repeat or type), one below 0.6, or containing a date, time
or number word with confidence below 0.7, is read back for
confirmation. Independently of confidence, a transcript in which a
phrase of one to six words repeats four or more times back to back is
rejected as a decoder loop, a known Whisper failure that we observed
both in the HF and whisper.cpp runtimes (Section~\ref{sec:ondevice}).
The raw transcript is never rewritten; user corrections are stored next
to it, so WER remains measurable. Fig.~\ref{fig:pipeline} shows the
path from audio to a scheduled reminder and the adaptation loop.

\subsection{Personal Adaptation on the Device}
\label{sec:personal}

The accent adapter treats every East African speaker alike. To adapt to
one user, the assistant enrols the user's voice the way a phone enrols a
fingerprint: at first run the user reads 64 short sentences of 5 to 15
words, 52 for training (490 words, about four minutes of speech) and
twelve check sentences that are never trained on and repeat none of
them. The sentences are written for the assistant's task rather than
taken from AfriSpeech: assistant commands (``Remind me to pay school
fees on Friday at three p.m.''; 18 training and 4 check sentences),
times, dates, amounts and numbers in several spoken forms (8 and 2),
since these are the words whose errors set the wrong reminder, Ugandan
names, places and local words that Whisper rarely hears (Okello,
Namusoke, Wandegeya, Ntungamo, boda boda, matooke; 8 and 2), and
everyday speech for general coverage of the user's sounds (18 and 4).
Numbers are written as words so that the training target is exactly
what is read, and the assistant's name never occurs, because the same
recordings later serve as the user's negative examples for the
wake-word verifier (Section~\ref{sec:wake}). Training may start after
30 training and all check sentences. A personal LoRA adapter (rank 8, $\alpha{=}16$, on
the query, key, value and output projections of every encoder and
decoder attention layer) is then trained on the device on top of the
deployed accent model, with AdamW (learning rate $10^{-4}$, constant
after a five-step warm-up, no weight decay or dropout), batches of eight
utterances and eight passes. Because a user has no development set, the
recipe is fixed in advance on separate speakers
(Section~\ref{sec:personal_results}). The personal model replaces the
accent model only if it makes fewer word errors on the user's own check
sentences, a reduced form of the promotion gate, and the user can roll
it back.

Training runs in whisper.cpp's tensor library, ggml, so the same code
runs on Android, Windows and iOS. ggml has automatic differentiation but
cannot differentiate layer normalisation or GELU, both of which Whisper
uses, so we write the backward pass by hand from ggml operations:
LoRA-augmented linear layers, layer normalisation, tanh-approximated
GELU and multi-head attention. To fit a phone's memory the encoder runs
forward once, keeping only each layer's input; the decoder runs forward
and backward to give the gradient at the encoder output; each encoder
layer is then recomputed from its input and back-propagated, from the
top. Frozen weights stay in the deployed quantised format for the
forward pass, the backward pass uses transposed f16 copies, and
gradients are scaled by $2^{10}$ inside the graphs so that small values
survive f16 arithmetic. Log-mel features are computed exactly as in
whisper.cpp, and the enrolment sentences ship with their token ids.
After training, $s\,BA$ is merged into each adapted weight, which is
requantised to the model's own format, so the result is an ordinary
whisper.cpp model. A checkpoint with the optimiser state is written
after every pass, so an interrupted run resumes exactly.

\begin{figure}[htbp]
  \centering
  \includegraphics[width=0.85\columnwidth]{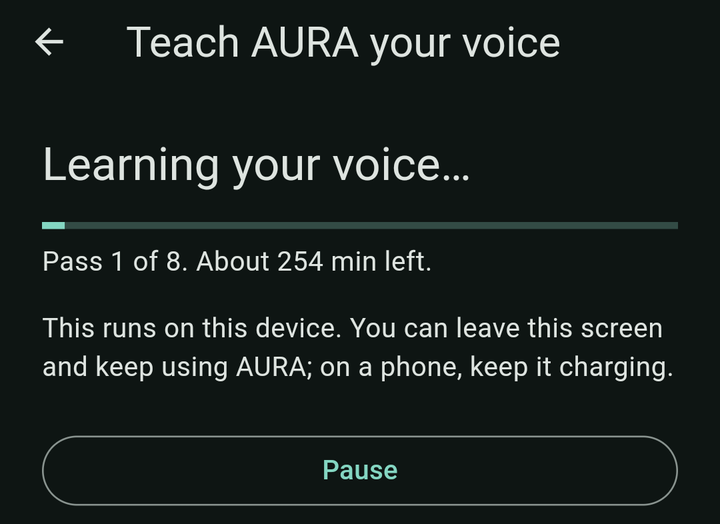}
  \caption{The assistant learning its user's voice on the Samsung
  Galaxy S8+ (Android~9, 2017): the first of eight passes with base.en,
  with the time the app estimates is left (254~min) and a button to
  pause; training continues if the screen is closed. Screenshot of the
  released build.}
  \label{fig:app_training}
\end{figure}

For the user, enrolment training is a background job. After
\emph{Start learning}, an Android foreground service with a visible
notification keeps the phone awake while a background isolate loads
the chosen model, computes the features of the recordings and runs the
eight passes (52 sentences give seven steps per pass, in a new random
order each pass); the screen shows the pass and the time left
(Fig.~\ref{fig:app_training}), and the user may keep using the phone or
pause. The merged model
and the twelve check sentences, transcribed by both models with the
assistant's own decoding, then decide the switch, and the screen
reports both error counts. Since Whisper's encoder always processes a
30~s window, a pass costs about the same per sentence whatever its
length: on the 2017 test phone, 16~s for tiny.en and 39~s for base.en,
so the 416 sentence-passes of a full enrolment take about one and a
half to two hours for tiny.en and four and a half for base.en, and
the check a few minutes more.

\subsection{Hands-Free Activation}
\label{sec:wake}

Commercial assistants wake on a spoken name using a dedicated low-power
processor that listens continuously; third-party apps cannot use it, so
a wake word in our assistant has to run on the main processor and costs
battery. Whisper is far too expensive to run continuously, so the
assistant listens in three layers, each running only when the previous
one needs it: an energy gate that skips the rest while the room is
quiet, a small wake-word detector that runs when there is sound, and
Whisper, which runs only after the name is heard to transcribe the
command. The feature is off by default; on Android it runs as a
foreground service with a visible notification, and audio is examined
on the device and discarded unless the name is heard. iOS does not allow
third-party apps to listen in the background, so there the assistant is
reached through Siri.

The detector follows openWakeWord~\cite{openwakeword}: a 32-band mel
spectrogram every 10~ms, Google's speech-embedding
network~\cite{lin2020} over the last 76 mel frames every 80~ms (96
values), and a classifier over the last 16 embeddings (1.28~s). We
train the classifier for ``AURA'' (a 214k-parameter network of two
128-unit layers with layer normalisation) on synthetic positives from
22 Piper TTS voices, including multi-speaker LibriTTS-R, VCTK and
L2-ARCTIC voices, with spellings such as ``Owra'' standing in for the
East African pronunciation [aura], mixed with noise or babble at 5 to
30~dB SNR; negatives are 256 hours of real speech (AfriSpeech-200
train in all its accents, 156~h, and LibriSpeech train-clean-100,
101~h; any utterance containing ``aura'' removed, 30\% with added
noise) and
synthetic confusable phrases (``Laura'', ``aurora'', ``or a'', ``hour'',
``Arua''). Training runs in three rounds of 12,000 steps; after each
round the 100,000 negative windows the classifier scores highest are
mined and mixed into later batches. A tenth of the training speakers
(91 of 915) is held out, and the checkpoint kept is the one with the
best recall on their clips at the threshold that gives 0.5 false
accepts per hour on validation speech (AfriSpeech dev and LibriSpeech
dev-clean, 6.8 hours played as one stream); that threshold is shipped.

For the phone we port the feature networks to C++ in the same library as
the recogniser, so no further runtime is needed. Two properties of the
network make it cheap while giving the same scores: consecutive
embedding windows overlap by 68 of 76 frames and the network reduces
time by exactly the 8-frame step, so each layer keeps its previous
output and computes only its newest rows; and the spectrogram's kernels
are a windowed discrete Fourier transform, so an FFT replaces them. The
energy gate skips the embedding network while the energy of every 80~ms
step in the classifier's 1.28~s context stays within 10~dB of a running
noise floor, and catches up on the skipped windows when sound starts,
so gating does not change any score.

Like the recogniser, the detector is personalised. During enrolment the
user says ``AURA'' eight times, once per recording and the way they
will call the assistant, under a minute in all; a logistic-regression
verifier is trained on the device in about five seconds on the
detector's features, with the best window of each of these recordings
as positives and up to 2,000 windows of the user's enrolment sentences
as negatives (the custom-verifier idea of openWakeWord). The negatives
are the same voice, microphone and room saying anything but the name,
and cost the user no extra recording. With a verifier, a detection needs the general model's
score to exceed a threshold calibrated on the user's recordings (0.8
times their lower-quartile score, capped at the general threshold) and
the verifier to accept the window.

\begin{table}[htbp]
  \caption{Size of the Deployed GGML Models ($s{=}0.5$)}
  \label{tab:sizes}
  \centering
  \renewcommand{\arraystretch}{1.15}
  \begin{adjustbox}{max width=\columnwidth}\begin{tabular}{lrrrr}
    \toprule
    \textbf{Model} & \textbf{Params} & \textbf{f16} & \textbf{q8\_0} &
    \textbf{q5\_1} \\
    \midrule
    tiny.en  &  39M &  78 MB &  44 MB &  32 MB \\
    base.en  &  74M & 148 MB &  82 MB &  60 MB \\
    small.en & 244M & 488 MB & 264 MB & 190 MB \\
    \bottomrule
  \end{tabular}\end{adjustbox}
\end{table}

\section{Experiments and Results}
\label{sec:experiments}

\subsection{Setup}
\label{sec:setup}

Adapters are trained with AdamW, learning rate $5\times10^{-4}$ with
10\% linear warm-up and linear decay, batch size 16, fp16 autocast, for
up to five epochs with early stopping (patience 3) on a dev split
drawn from the training speakers (nine of the 72 speakers, 1,076
utterances), so the official dev and test splits are never used for
checkpoint selection. The small.en adapter's best epoch was 3; one
run takes 38 minutes on an NVIDIA RTX 5070 Ti (16~GB). Software:
PyTorch 2.8.0, Transformers 4.55.2, PEFT 0.17.1. Decoding is greedy
with at most 200 new tokens. Before scoring, references and hypotheses
are normalised identically: text is lower-cased, curly apostrophes are
mapped to straight ones, every character that is not a letter, a digit,
a space or a word-internal apostrophe becomes a space, and runs of
spaces are collapsed. Numbers are not verbalised, so ``15'' and
``fifteen'' count as different words; this penalises all systems alike.
WER is the word-level Levenshtein distance summed over all utterances
and divided by the total number of reference words.
Unless stated otherwise, results are on the 728-utterance test split
with the HF Transformers runtime.

\subsection{Benchmark of Pretrained Models}

Table~\ref{tab:benchmark} reports the pretrained baselines and our
adapter. Spoken punctuation accounts for 5.7--8.1 points of every stock
Whisper model's raw WER, and removing it changes the ranking of the three largest
models. The intronhealth/afrispeech-whisper-medium-all model, a full
fine-tune of whisper-medium on all of AfriSpeech-200 by the dataset's
authors, produces no spoken punctuation, so its raw and cleaned scores
coincide.

\begin{table}[htbp]
  \caption{WER on the East African Test Split (728 Utterances)}
  \label{tab:benchmark}
  \centering
  \renewcommand{\arraystretch}{1.15}
  \begin{adjustbox}{max width=\columnwidth}\begin{tabular}{lrccc}
    \toprule
    \textbf{Model} & \textbf{Params} & \textbf{Raw} & \textbf{Clean} &
    \textbf{Unseen} \\
    \midrule
    large-v3-turbo        & 809M & 0.244 & 0.163 & 0.164 \\
    medium.en             & 769M & 0.239 & 0.177 & 0.178 \\
    AfriSpeech medium-all & 769M & 0.190 & 0.190 & 0.193 \\
    small.en              & 244M & 0.279 & 0.208 & 0.210 \\
    small                 & 244M & 0.291 & 0.217 & 0.219 \\
    base.en               &  74M & 0.394 & 0.327 & 0.330 \\
    tiny.en               &  39M & 0.442 & 0.385 & 0.388 \\
    \midrule
    small.en + LoRA, $s{=}1$   & 244M & 0.169$^\dagger$ & 0.168$^\dagger$ & 0.170$^\dagger$ \\
    small.en + LoRA, $s{=}0.5$ & 244M & \textbf{0.153}$^\dagger$ & \textbf{0.151}$^\dagger$ & \textbf{0.153}$^\dagger$ \\
    base.en + LoRA, $s{=}0.5$  &  74M & 0.208 & 0.205 & 0.206 \\
    tiny.en + LoRA, $s{=}0.5$  &  39M & 0.258 & 0.254 & 0.256 \\
    \bottomrule
  \end{tabular}\end{adjustbox}
  \\[2pt]
  \footnotesize Adapter rows: mean of three seeds. Unseen: the 701 test
  utterances whose sentence does not occur in training.
\end{table}

\subsection{Adapters Across Model Sizes}

\begin{figure}[htbp]
  \centering
  \includegraphics[width=\columnwidth]{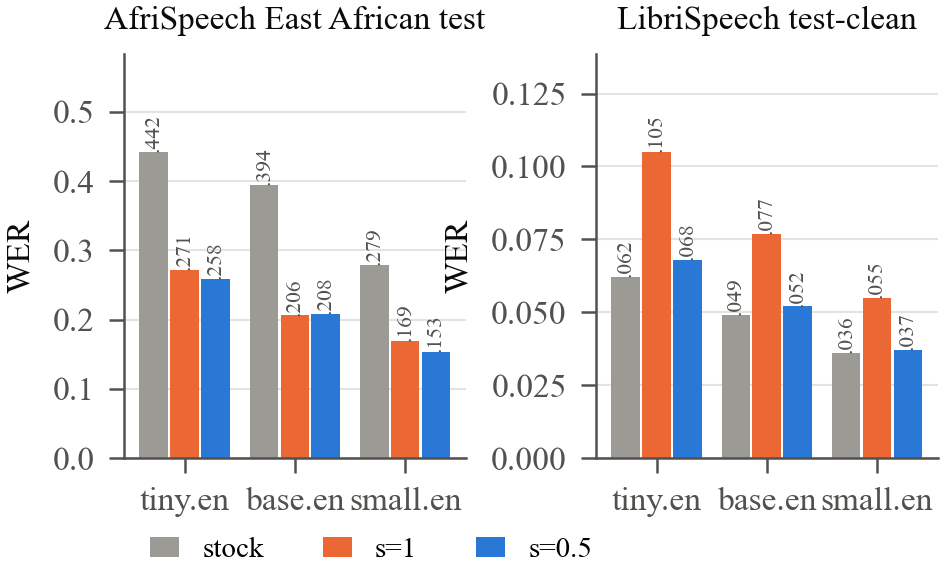}
  \caption{Table~\ref{tab:sizes_results} as bars. Left: AfriSpeech East
  African test WER. Right: LibriSpeech test-clean WER, the check for
  forgetting. Full-strength adapters ($s{=}1$) gain the most on accented
  speech but raise general-English error by 40 to 70\%; halving the
  update ($s{=}0.5$) keeps almost all of the accented gain and most of
  the general accuracy.}
  \label{fig:model_sizes}
\end{figure}

Adaptation helps every size (Table~\ref{tab:sizes_results} and
Fig.~\ref{fig:model_sizes}). On raw
WER the adapted base.en (0.208 at $s{=}0.5$) is better than stock
medium.en (0.239) with a tenth of the parameters, and the adapted
tiny.en (0.258) is better than stock small.en (0.279). Both comparisons
depend on spoken punctuation, however: on cleaned WER
(Table~\ref{tab:benchmark}) stock medium.en and small.en lead (0.177
and 0.208 against 0.205 and 0.254). What survives the correction is a
gain of about one model size: the adapted base.en matches stock
small.en (0.205 against 0.208) with a third of the parameters, and the
adapted tiny.en is well ahead of stock base.en (0.254 against 0.327).
For
base.en, scaling to $s{=}0.5$ costs nothing on accented English (0.208
against 0.206 at full strength) and removes most of the forgetting
(LibriSpeech 0.052 against 0.077; stock 0.049).

\begin{table}[htbp]
  \caption{AfriSpeech Test WER and LibriSpeech Test-Clean WER by Model Size
  and Adapter Strength}
  \label{tab:sizes_results}
  \centering
  \renewcommand{\arraystretch}{1.15}
  \begin{adjustbox}{max width=\columnwidth}\begin{tabular}{llcc}
    \toprule
    \textbf{Model} & \textbf{Variant} & \textbf{AfriSpeech} &
    \textbf{LibriSpeech} \\
    \midrule
    \multirow{3}{*}{small.en}
      & stock      & 0.279 & 0.036 \\
      & $s{=}1$    & 0.169 $\pm$ 0.010 & 0.055 $\pm$ 0.001 \\
      & $s{=}0.5$  & \textbf{0.153 $\pm$ 0.003} & \textbf{0.037 $\pm$ 0.000} \\
    \midrule
    \multirow{3}{*}{base.en}
      & stock      & 0.394 & 0.049 \\
      & $s{=}1$    & 0.206 $\pm$ 0.001 & 0.077 $\pm$ 0.004 \\
      & $s{=}0.5$  & 0.208 $\pm$ 0.001 & 0.052 $\pm$ 0.001 \\
    \midrule
    \multirow{3}{*}{tiny.en}
      & stock      & 0.442 & 0.062 \\
      & $s{=}1$    & 0.271 $\pm$ 0.004 & 0.105 $\pm$ 0.002 \\
      & $s{=}0.5$  & 0.258 $\pm$ 0.004 & 0.068 $\pm$ 0.002 \\
    \bottomrule
  \end{tabular}\end{adjustbox}
  \\[2pt]
  \footnotesize Adapter rows: mean $\pm$ s.d.\ over three seeds (1234, 2,
  3).
\end{table}

\subsection{Ablations and Seed Variance}

Table~\ref{tab:ablations} varies the rank and the adapted modules of
the small.en adapter. Across three seeds the default configuration
spans 0.157--0.176 raw WER. Most of that spread comes from single
utterances: seeds 1234 and 3 each fall into one decoder repetition loop
on the test set, inserting 189 and 166 words, which alone adds 0.015 and
0.013 WER. With the loop utterances excluded and spoken punctuation
removed, the three seeds lie within 0.156--0.160, and every ablation
within 0.157--0.161. Rank and module choice therefore make no
measurable difference, and one decoder failure can move a Whisper
adapter's test WER by more than a point. All configurations forget to a
similar degree (LibriSpeech 0.053--0.058).

\begin{table}[htbp]
  \caption{Ablations of the small.en Adapter ($s{=}1$)}
  \label{tab:ablations}
  \centering
  \renewcommand{\arraystretch}{1.15}
  \begin{adjustbox}{max width=\columnwidth}\begin{tabular}{lcccc}
    \toprule
    \textbf{Configuration} & \textbf{Raw} & \textbf{Clean, no loops} &
    \textbf{Loops} & \textbf{LS} \\
    \midrule
    $r{=}32$, attention, seed 1234 & 0.173 & 0.156 & 1 & 0.054 \\
    $r{=}32$, attention, seed 2    & 0.157 & 0.157 & 0 & 0.054 \\
    $r{=}32$, attention, seed 3    & 0.176 & 0.160 & 1 & 0.056 \\
    $r{=}8$, attention             & 0.161 & 0.161 & 0 & 0.053 \\
    $r{=}64$, attention            & 0.161 & 0.160 & 0 & 0.058 \\
    $r{=}32$, attention + MLP      & 0.160 & 0.157 & 1 & 0.057 \\
    \bottomrule
  \end{tabular}\end{adjustbox}
  \\[2pt]
  \footnotesize AfriSpeech test WER. Clean, no loops: spoken punctuation
  removed and utterances with a decoder loop (a phrase of one to six
  words repeated four or more times in a row) excluded. Loops: test
  utterances with a loop. LS: LibriSpeech test-clean WER. Seeds set
  Python's and PyTorch's random number generators (data order, LoRA
  initialisation, dropout); the dev split is fixed across seeds.
\end{table}

\subsection{Forgetting and Its Mitigation}
\label{sec:forgetting}

At full strength the small.en adapter raises LibriSpeech test-clean WER
from 0.036 to 0.055, a 50\% relative increase. This would fail the
gate's general-regression limit of 0.01. We compare two mitigations:
strength scaling (\ref{eq:strength}) and experience replay, in which
25\% or 50\% extra LibriSpeech train-clean-100 utterances are mixed into
the AfriSpeech training set.

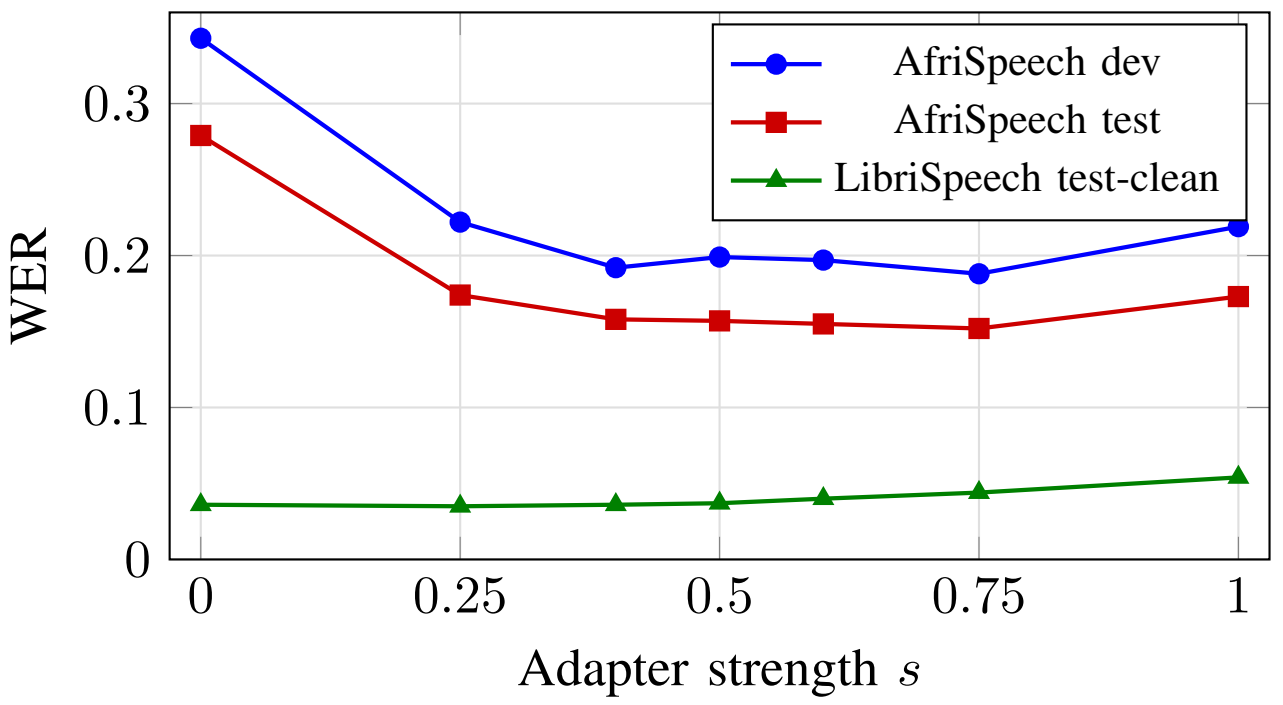
\begin{figure}[htbp]
  \centering
  \begin{tikzpicture}
    \begin{axis}[
      width=\columnwidth, height=5.2cm,
      xlabel={Adapter strength $s$}, ylabel={WER},
      xmin=-0.03, xmax=1.03, ymin=0, ymax=0.36,
      xtick={0,0.25,0.5,0.75,1},
      legend style={font=\footnotesize, at={(0.98,0.98)}, anchor=north east},
      grid=major, grid style={gray!25},
      every axis plot/.append style={thick, mark size=1.6pt}]
      \addplot[mark=*, color=blue] coordinates {
        (0,0.343) (0.25,0.222) (0.4,0.192) (0.5,0.199) (0.6,0.197)
        (0.75,0.188) (1,0.219)};
      \addlegendentry{AfriSpeech dev}
      \addplot[mark=square*, color=red!80!black] coordinates {
        (0,0.279) (0.25,0.174) (0.4,0.158) (0.5,0.157) (0.6,0.155)
        (0.75,0.152) (1,0.173)};
      \addlegendentry{AfriSpeech test}
      \addplot[mark=triangle*, color=green!50!black] coordinates {
        (0,0.036) (0.25,0.035) (0.4,0.036) (0.5,0.037) (0.6,0.040)
        (0.75,0.044) (1,0.054)};
      \addlegendentry{LibriSpeech test-clean}
    \end{axis}
  \end{tikzpicture}
  \caption{Strength sweep of the small.en adapter (seed 1234). $s{=}0$
  is the stock model.}
  \label{fig:strength}
\end{figure}

Fig.~\ref{fig:strength} shows the strength sweep. Raw accented WER
falls from 0.279 at $s{=}0$ to a broad minimum around
$s{=}0.5$--$0.75$ and rises again to 0.173 at $s{=}1$, while
LibriSpeech WER stays within 0.001 of the stock model up to $s{=}0.5$.
The rise at $s{=}1$ on accented data is not a gradual overshoot,
however. It comes from one test utterance on which the full-strength
model loops (189 inserted words); without it, cleaned WER at $s{=}1$ is
0.156, against 0.155 at $s{=}0.5$ and 0.150 at $s{=}0.75$
(Table~\ref{tab:sweep}). Over the three seeds, $s{=}0.5$ produces no
loops and lowers loop-free cleaned WER for every seed (0.155, 0.149,
0.149 against 0.156, 0.157, 0.160 at $s{=}1$). Scaling down therefore
helps accented English slightly and makes the decoder clearly more
robust, while its main effect is on general English.

\begin{table}[htbp]
  \caption{Strength Sweep of the small.en Adapter on AfriSpeech Test
  (Seed 1234)}
  \label{tab:sweep}
  \centering
  \renewcommand{\arraystretch}{1.15}
  \begin{adjustbox}{max width=\columnwidth}\begin{tabular}{lcccccc}
    \toprule
    $s$ & \textbf{Raw} & \textbf{Clean} & \textbf{Gap} & \textbf{Ins.} &
    \textbf{Loops} & \textbf{LS} \\
    \midrule
    0    & 0.279 & 0.208 & 0.071 & 804 & 0 & 0.036 \\
    0.25 & 0.174 & 0.165 & 0.009 & 512 & 0 & 0.035 \\
    0.5  & 0.157 & 0.155 & 0.002 & 427 & 0 & 0.037 \\
    0.75 & 0.152 & 0.150 & 0.002 & 376 & 0 & 0.044 \\
    1    & 0.173 & 0.172 & 0.001 & 544 & 1 & 0.054 \\
    \bottomrule
  \end{tabular}\end{adjustbox}
  \\[2pt]
  \footnotesize Gap: raw minus clean WER, the errors due to spoken
  punctuation. Ins.: insertions after spoken punctuation is removed
  (12,316 reference words). LS: LibriSpeech test-clean WER.
\end{table}

Table~\ref{tab:mitigation} compares the mitigations. Strength scaling
at $s{=}0.5$ is better than both replay runs on both test sets, and it
needs no training, whereas the replay runs took 112 and 136 minutes. Replay keeps
part of the general-English accuracy (0.039--0.041) but not all of it.

\begin{table}[htbp]
  \caption{Forgetting Mitigation for small.en}
  \label{tab:mitigation}
  \centering
  \renewcommand{\arraystretch}{1.15}
  \begin{adjustbox}{max width=\columnwidth}\begin{tabular}{lccc}
    \toprule
    \textbf{Method} & \textbf{AfriSpeech} & \textbf{LibriSpeech} &
    \textbf{Train (min)} \\
    \midrule
    Stock                    & 0.279 & 0.036 & -- \\
    Adapter, $s{=}1$         & 0.169 & 0.055 & 38 \\
    Replay 25\%              & 0.160 & 0.041 & 112 \\
    Replay 50\%              & 0.161 & 0.039 & 136 \\
    Adapter, $s{=}0.5$       & \textbf{0.153} & \textbf{0.037} & 0 extra \\
    \bottomrule
  \end{tabular}\end{adjustbox}
  \\[2pt]
  \footnotesize Adapter rows: mean of three seeds. Replay: one seed; its
  early stopping used a dev split that also contains LibriSpeech.
\end{table}

\emph{Choosing $s$ without test data.} Fig.~\ref{fig:strength} and
Table~\ref{tab:sweep} use test data, so we repeated the choice with
development data only: AfriSpeech dev for accented English and
LibriSpeech dev-clean (2,703 utterances, 40 speakers disjoint from
test-clean) for general English. On AfriSpeech dev, every small.en
strength from 0.4 to 0.75 lies within 0.011 WER of the best (0.188 at
$s{=}0.75$), which is within the noise of 554 utterances. On dev-clean,
stock small.en, base.en and tiny.en score 0.038, 0.050 and 0.064, and
the full-strength adapters 0.057, 0.075 and 0.106. A per-model rule
that picks the best AfriSpeech dev WER among the strengths that keep
dev-clean WER within the gate's limit of $+0.01$ chooses $s{=}0.75$ for
small.en (dev-clean $+0.009$; test 0.152) and $s{=}0.5$ for base.en and
tiny.en, the same choices as with test-clean. We nevertheless ship
$s{=}0.5$ for all sizes as one fixed default, since it is within dev
noise of the best for small.en and leaves more margin on general
English. With dev-clean as the general set, the full gate rejects all
three full-strength adapters for forgetting ($+0.019$, $+0.026$ and
$+0.042$ for small.en, base.en and tiny.en) and promotes all nine
$s{=}0.5$ adapters (three seeds of each size; general change between
$-0.0004$ and $+0.006$). The 95\% intervals of the accented WER change
for the seed-1234 adapters are $[-0.132, -0.111]$ for small.en,
$[-0.239, -0.152]$ for base.en and $[-0.225, -0.162]$ for tiny.en, and
no subgroup with ten or more utterances regresses. The decisions are
the same with test-clean as the general set.

\subsection{Per-Accent Results}

Table~\ref{tab:accents} breaks down the small.en results by accent.
Every accent improves over the stock model. Relative gains at $s{=}0.5$
range from 18\% (Kinyarwanda) to 62\% (Kiswahili); Luganda, the only
Ugandan accent in the test set, improves by 35\%. The 95\% paired
bootstrap interval of the change excludes zero for every accent except
Kinyarwanda (15 utterances, four speakers). The intervals resample
utterances, not speakers, so for the accents with one or two test
speakers they describe those speakers only; we claim accent-level
improvements for Swahili (61 speakers) and Luganda (11 speakers).

\begin{table}[htbp]
  \caption{Per-Accent Test WER, small.en}
  \label{tab:accents}
  \centering
  \renewcommand{\arraystretch}{1.15}
  \setlength{\tabcolsep}{3.5pt}
  \begin{adjustbox}{max width=\columnwidth}\begin{tabular}{lrrcccc}
    \toprule
    \textbf{Accent} & \textbf{Utt.} & \textbf{Spk.} & \textbf{Stock} &
    $s{=}1$ & $s{=}0.5$ & \textbf{95\% CI} \\
    \midrule
    Swahili     & 519 & 61 & 0.264 & 0.164 & 0.140 & $[-0.132, -0.107]$ \\
    Luganda     &  44 & 11 & 0.328 & 0.231 & 0.214 & $[-0.171, -0.062]$ \\
    Kinyarwanda &  15 &  4 & 0.306 & 0.294 & 0.251 & $[-0.120, +0.015]$ \\
    Kikuyu      &  27 &  2 & 0.254 & 0.147 & 0.135 & $[-0.172, -0.079]$ \\
    Kiswahili   &  16 &  2 & 0.306 & 0.144 & 0.115 & $[-0.293, -0.116]$ \\
    Luhya       &  82 &  1 & 0.370 & 0.218 & 0.225 & $[-0.171, -0.120]$ \\
    Luo         &  15 &  1 & 0.258 & 0.133 & 0.114 & $[-0.204, -0.082]$ \\
    Meru        &  10 &  1 & 0.190 & 0.085 & 0.095 & $[-0.156, -0.042]$ \\
    \bottomrule
  \end{tabular}\end{adjustbox}
  \\[2pt]
  \footnotesize $s{=}1$: seed 1234. $s{=}0.5$: mean of three seeds. CI:
  95\% interval of the WER change from stock to $s{=}0.5$ (seed 1234),
  from a paired bootstrap with 2,000 resamples of utterances; the other
  two seeds give interval bounds within 0.03 of these.
\end{table}

\subsection{Cross-Accent Transfer}

To test whether the adapter learns East African English in general or
only the accents it saw, we trained small.en adapters with one accent
left out of training and evaluated them on that accent's dev and test
utterances (Table~\ref{tab:loao}). For Luganda we removed every
training utterance whose accent label mentions Luganda, including the
two speakers with mixed labels (770 utterances in total). The
Luganda-free adapter scores 0.177, almost the same as the adapter
trained on all accents (0.175), against 0.261 for the stock model. The
Kikuyu-free adapter recovers most of the gain (0.205 against 0.192;
stock 0.320). The Kinyarwanda-free adapter is even slightly better than
the full adapter (0.284 against 0.312), which is within the noise of 29
utterances. The adaptation therefore transfers across East African
accents, which matters for Ugandan users whose accents are thinly
represented in AfriSpeech.

\begin{table}[htbp]
  \caption{Leave-One-Accent-Out WER (small.en, $s{=}1$)}
  \label{tab:loao}
  \centering
  \renewcommand{\arraystretch}{1.15}
  \begin{adjustbox}{max width=\columnwidth}\begin{tabular}{lrrccc}
    \toprule
    \textbf{Held-out accent} & \textbf{Utt.} & \textbf{Spk.} &
    \textbf{Stock} & \textbf{All accents} & \textbf{Held out} \\
    \midrule
    Luganda     & 193 & 16 & 0.261 & 0.175 & 0.177 \\
    Kikuyu      &  66 &  3 & 0.320 & 0.192 & 0.205 \\
    Kinyarwanda &  29 &  5 & 0.390 & 0.312 & 0.284 \\
    \bottomrule
  \end{tabular}\end{adjustbox}
  \\[2pt]
  \footnotesize Raw WER on the held-out accent's dev and test
  utterances. All accents: the seed-1234 adapter trained on every
  accent. Held out: an adapter trained with the same settings but
  without any utterance of that accent. At $s{=}0.5$ the held-out
  adapters score 0.155, 0.196 and 0.268.
\end{table}

\subsection{On-Device Accuracy and Latency}
\label{sec:ondevice}

We ran the merged models in whisper.cpp (version 1.9.5) with the
defaults of its command-line program: beam search with five beams,
timestamp prediction, and
fallback to sampling at higher temperatures when a segment looks
unreliable. Table~\ref{tab:ondevice} gives WER on the full test split
and latency on the desktop CPU (AMD Ryzen 9 9900X, four threads, one
model at a time).

The deployed $s{=}0.5$ models keep the adaptation in every format. In
f16 their WER matches the HF runtime to within 0.005 (small.en 0.152 vs
0.157, base.en 0.208 vs 0.208, tiny.en 0.255 vs 0.254), so merging and
GGML conversion preserve the adapter. Quantisation changes the adapted
models' WER by at most 0.008 (q8\_0 and q5\_1 against f16) while
shrinking the files to about 55\% and 40\% of their f16 size
(Table~\ref{tab:sizes}). The merged adapter adds no latency: every
adapted model is as fast as the stock model of the same size and
format, or up to 0.05~s faster, since it inserts fewer words.
On this CPU, q8\_0 is the fastest format (24--27\% faster than f16) and
q5\_1 lies in between (12--21\%).

The full-strength small.en model scored 0.165 under whisper.cpp against
0.288 for stock small.en, and the gate promoted it (95\% CI of the
change $[-0.147, -0.087]$). The decoder loop seen in the HF evaluation
reproduces in whisper.cpp (190 inserted words on one utterance) despite
the temperature fallback. At $s{=}0.5$, one 12-word utterance still
sends base.en into a loop on a single digit in f16 and q5\_1 (107 and
106 inserted words), as it does stock base.en in q5\_1, so this loop
comes from the base model rather than the adapter. Such cases motivate
the assistant's loop rejection (Section~\ref{sec:deploy}).

\begin{table}[htbp]
  \caption{whisper.cpp WER on the Test Split and Desktop Latency}
  \label{tab:ondevice}
  \centering
  \renewcommand{\arraystretch}{1.15}
  \begin{adjustbox}{max width=\columnwidth}\begin{tabular}{llccccc}
    \toprule
    & & \multicolumn{2}{c}{\textbf{Stock}} & \multicolumn{2}{c}{\textbf{$s{=}0.5$}} & \\
    \cmidrule(lr){3-4}\cmidrule(lr){5-6}
    \textbf{Model} & \textbf{Format} & \textbf{Raw} & \textbf{Clean} &
    \textbf{Raw} & \textbf{Clean} & \textbf{Lat. (s)} \\
    \midrule
    small.en & f16    & 0.288 & 0.212 & 0.152 & 0.150 & 2.26 \\
    small.en & q8\_0  & 0.290 & 0.213 & 0.154 & 0.152 & 1.72 \\
    small.en & q5\_1  & 0.290 & 0.211 & 0.156 & 0.153 & 1.99 \\
    \midrule
    base.en  & f16    & 0.361 & 0.286 & 0.208 & 0.204 & 0.85 \\
    base.en  & q8\_0  & 0.363 & 0.289 & 0.200 & 0.195 & 0.63 \\
    base.en  & q5\_1  & 0.367 & 0.293 & 0.208 & 0.204 & 0.71 \\
    \midrule
    tiny.en  & f16    & 0.440 & 0.373 & 0.255 & 0.246 & 0.50 \\
    tiny.en  & q8\_0  & 0.441 & 0.373 & 0.256 & 0.247 & 0.37 \\
    tiny.en  & q5\_1  & 0.457 & 0.396 & 0.263 & 0.255 & 0.40 \\
    \bottomrule
  \end{tabular}\end{adjustbox}
  \\[2pt]
  \footnotesize 728 test utterances. Clean: spoken punctuation removed
  from the hypotheses. Lat.: mean wall time per utterance of the
  $s{=}0.5$ model on an AMD Ryzen 9 9900X with four threads, one
  whisper.cpp process per utterance including model loading.
\end{table}

Decoding without timestamp tokens (whisper.cpp's \texttt{-nt} option)
improves every f16 model on the full test split. WER falls by 0.005 to
0.022 (stock and adapted small.en from 0.288 to 0.278 and from 0.152 to
0.147, base.en from 0.361 to 0.355 and from 0.208 to 0.195, tiny.en
from 0.440 to 0.418 and from 0.255 to 0.236), largely through fewer
inserted words, and decoding is 2--10\% faster. The adapter's gain is
about the same in both modes (0.131 to 0.182 against 0.136 to 0.185
with timestamps). The assistant does not use word timings, so it now
decodes with \texttt{-nt}. Tables~\ref{tab:ondevice} and~\ref{tab:phone}
report decoding with timestamps; Table~\ref{tab:phone_nt} gives the
phone results with \texttt{-nt}.

On the phone we ran the same whisper.cpp version, built with the
Android NDK (r27b) for 64-bit ARM, on a Samsung Galaxy S8+ (SM-G9550,
Snapdragon 835, 4~GB of RAM, Android~9) with four threads. To keep the
run to a few hours we used 80 test utterances stratified by accent
(698~s of audio, 1.7 to 20.6~s each). The assistant keeps the model
loaded, so latency excludes model loading (0.2 to 0.7~s). Before each
model the phone cooled until its battery was at 34~$^\circ$C, for at
most ten minutes; during the runs the battery stayed between 34 and
39~$^\circ$C. Table~\ref{tab:phone} gives the results.

Phone WER is within 0.008 of the desktop WER of the same model on the
same utterances. The f16 transcripts are identical to the desktop on 76
and 78 of the 80 utterances (tiny.en and base.en), the quantised ones on
53 to 71, since ARM and x86 use different quantised kernels. The
adapter's gain carries over: in q5\_1, cleaned WER falls from 0.407 to
0.266 for tiny.en and from 0.295 to 0.183 for base.en, and the adapted
models are again no slower than stock (5.5 against 6.1~s and 11.0
against 11.5~s). The adapted tiny.en runs faster than real time in every
format (RTF 0.55 to 0.81), base.en takes 1.1 to 1.8 times the audio
duration, and small.en 4.1 times (36~s per utterance), which is too slow
for an interactive assistant on this phone. As on the desktop, q8\_0 is
the fastest format, while q5\_1 needs the least memory (129~MiB for
tiny.en, 196~MiB for base.en). The encoder takes half (tiny.en, q8\_0)
to four-fifths (small.en) of the time, and its time does not depend on
the utterance length, because whisper.cpp encodes a full 30~s window.
Commands shorter than 5~s therefore still take 3.6~s with tiny.en and
8.0~s with base.en in q8\_0.

\begin{figure}[htbp]
  \centering
  \includegraphics[width=\columnwidth]{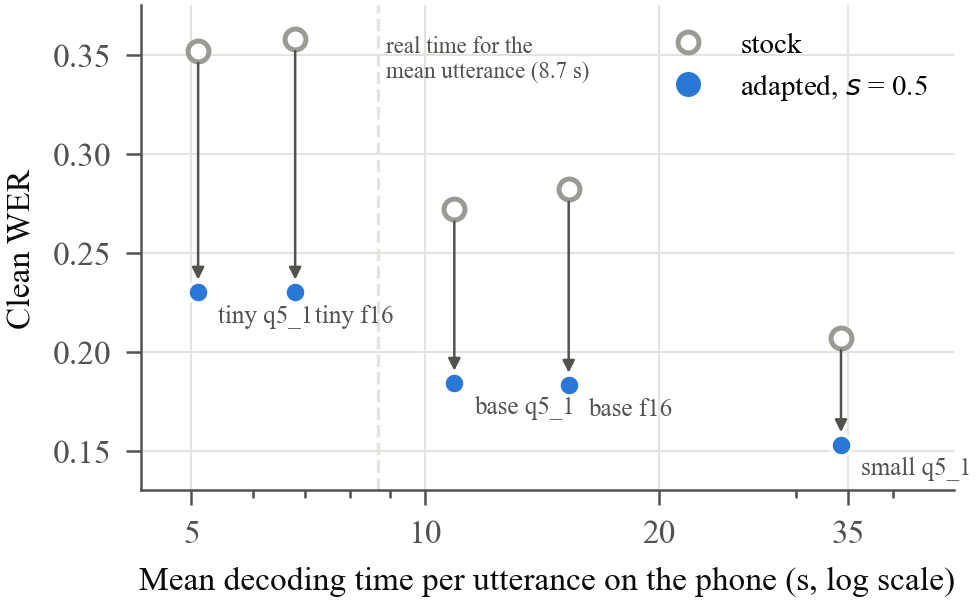}
  \caption{Accuracy against speed on the 2017 phone with
  \texttt{-nt} decoding (Table~\ref{tab:phone_nt}). Each arrow runs from
  the stock model (open circle) to its adapted counterpart (filled)
  at the same size and format; the adapter lowers cleaned WER without
  changing latency. The adapted tiny.en is more accurate than the stock
  base.en, and the adapted base.en matches the stock small.en at under
  a third of its latency. Only tiny.en decodes the mean utterance
  (8.7~s of audio) faster than real time.}
  \label{fig:phone_tradeoff}
\end{figure}

We also ran the phone with \texttt{-nt}, the assistant's decoding, on
the same utterances (Table~\ref{tab:phone_nt} and
Fig.~\ref{fig:phone_tradeoff}). This run includes the
stock models in f16 and stock small.en, but no q8\_0 models. Its f16
transcripts are identical to the desktop with \texttt{-nt} on 76 to 80
of the 80 utterances, and WER agrees to within 0.002. Against decoding
with timestamps, \texttt{-nt} lowers cleaned WER for every model run in both modes except
the adapted base.en in q5\_1, which is unchanged (for example, adapted
tiny.en in q5\_1 from 0.266 to 0.230, adapted small.en from 0.159 to
0.153). It is also 1 to 14\% faster, although most of these runs started
warmer, because the ten-minute cool-down limit was reached; the battery
stayed between 34 and 44~$^\circ$C. The adapter's gain is smaller than
with timestamps, since \texttt{-nt} helps the stock models more, but
remains large: cleaned WER falls from 0.352 to 0.230 for tiny.en, from
0.272 to 0.184 for base.en and from 0.207 to 0.153 for small.en (all
q5\_1). In this mode the adapted base.en matches stock small.en (0.184
against 0.207 here, 0.192 against 0.201 on the full test split in f16
on the desktop; neither 95\% confidence interval of the difference
excludes zero) at under a third of its latency (10.9 against 35.7~s)
and less than half its memory (196 against 461~MiB). These measurements
use whisper.cpp's command-line program; the assistant itself runs the
same whisper.cpp version in-process with the same settings and keeps
the model loaded. Inside the assistant on the same phone, the adapted
base.en in q5\_1 produced transcripts identical to the command-line
program on all 80 utterances, at 10.6 against 10.9~s per utterance.

\begin{table}[htbp]
  \caption{WER and Latency on the Samsung Galaxy S8+ with \texttt{-nt}}
  \label{tab:phone_nt}
  \centering
  \renewcommand{\arraystretch}{1.15}
  \begin{adjustbox}{max width=\columnwidth}\begin{tabular}{llccccc}
    \toprule
    & & \multicolumn{2}{c}{\textbf{Clean WER}} & & & \\
    \cmidrule(lr){3-4}
    \textbf{Model} & \textbf{Format} & \textbf{Stock} & \textbf{$s{=}0.5$} &
    \textbf{Lat. (s)} & \textbf{RTF} & \textbf{MiB} \\
    \midrule
    tiny.en  & q5\_1 & 0.352 & 0.230 & 5.1  & 0.58 & 129 \\
    tiny.en  & f16   & 0.358 & 0.230 & 6.8  & 0.78 & 174 \\
    \midrule
    base.en  & q5\_1 & 0.272 & 0.184 & 10.9 & 1.25 & 196 \\
    base.en  & f16   & 0.282 & 0.183 & 15.3 & 1.76 & 282 \\
    \midrule
    small.en & q5\_1 & 0.207 & 0.153 & 34.3 & 3.93 & 462 \\
    \bottomrule
  \end{tabular}\end{adjustbox}
  \\[2pt]
  \footnotesize Same utterances and columns as Table~\ref{tab:phone},
  decoded without timestamp tokens.
\end{table}

\begin{table}[htbp]
  \caption{WER and Latency on a Samsung Galaxy S8+}
  \label{tab:phone}
  \centering
  \renewcommand{\arraystretch}{1.15}
  \begin{adjustbox}{max width=\columnwidth}\begin{tabular}{llccccc}
    \toprule
    & & \multicolumn{2}{c}{\textbf{Clean WER}} & & & \\
    \cmidrule(lr){3-4}
    \textbf{Model} & \textbf{Format} & \textbf{Stock} & \textbf{$s{=}0.5$} &
    \textbf{Lat. (s)} & \textbf{RTF} & \textbf{MiB} \\
    \midrule
    tiny.en  & q5\_1 & 0.407 & 0.266 & 5.5  & 0.63 & 129 \\
    tiny.en  & q8\_0 & ---   & 0.257 & 4.8  & 0.55 & 140 \\
    tiny.en  & f16   & ---   & 0.253 & 7.1  & 0.81 & 175 \\
    \midrule
    base.en  & q5\_1 & 0.295 & 0.183 & 11.0 & 1.26 & 196 \\
    base.en  & q8\_0 & ---   & 0.193 & 9.7  & 1.11 & 217 \\
    base.en  & f16   & ---   & 0.190 & 15.6 & 1.78 & 283 \\
    \midrule
    small.en & q5\_1 & ---   & 0.159 & 35.9 & 4.11 & 462 \\
    \bottomrule
  \end{tabular}\end{adjustbox}
  \\[2pt]
  \footnotesize 80 test utterances (698~s of audio); stock models
  measured in q5\_1 only. Lat.: mean decoding time per utterance of the
  $s{=}0.5$ model, model loaded. RTF: total decoding time over total
  audio duration. MiB: peak resident memory of the whisper.cpp process.
\end{table}

\subsection{Personal Adaptation on Held-Out Speakers}
\label{sec:personal_results}

\textit{Protocol.} AfriSpeech's test speakers have too little speech
each (at most 15 minutes, usually under five) to enrol and then test
them, so we hold out ten training speakers with 18 to 31 minutes each:
four Luganda (one of whom also reports Kiswahili), two Kinyarwanda, one
Kikuyu, one Luhya and two Swahili. Accent adapters for tiny.en, base.en
and small.en are retrained without them with the recipe of
Section~\ref{sec:setup} (7,008 training utterances from 62 speakers) and merged
at $s{=}0.5$, so the accent model has never heard these speakers, as for
a real user. Each speaker's recordings are put in a fixed random order
and cut into a gate set of twelve utterances, an enrolment pool of up to
ten minutes, and a test set of everything else (6.5 to 19.5 minutes per
speaker, 7,853 words in all) that is never used for training or for the
gate. The personal adapter uses the fixed recipe of
Section~\ref{sec:personal}; it was chosen on the five official dev
speakers (four minutes of enrolment each) from LoRA on all attention
layers, the encoder only, the decoder only, or the top two encoder
layers plus the decoder, with learning rates $10^{-4}$, $3\times10^{-4}$
and $10^{-3}$ and two to eight passes. Adapting all attention layers at
$10^{-4}$ for eight passes improved all five dev speakers; the decoder
alone helped least, so the device must back-propagate through the
encoder. Decoding here is greedy in the HF runtime; the paired bootstrap
resamples test utterances across all ten speakers.

\begin{table}[htbp]
  \caption{Personal Adaptation on Ten Held-Out Speakers: Test WER}
  \label{tab:personal}
  \centering
  \renewcommand{\arraystretch}{1.15}
  \begin{adjustbox}{max width=\columnwidth}\begin{tabular}{llrrrc}
    \toprule
    \textbf{Model} & \textbf{Adapters} & \textbf{WER} & \textbf{Clean} &
    \textbf{95\% CI of change} & \textbf{Better} \\
    \midrule
    tiny.en  & none (stock)          & 0.395 & 0.336 & & \\
             & accent                & 0.215 & 0.210 & & \\
             & accent + personal     & 0.211 & 0.208 & [$-$0.015, +0.014] & 7/10 \\
             & accent + personal, 10 min & 0.205 & 0.201 & [$-$0.017, $-$0.003] & 8/10 \\
    \midrule
    base.en  & none (stock)          & 0.329 & 0.259 & & \\
             & personal only         & 0.202 & 0.195 & [$-$0.137, $-$0.117] & 10/10 \\
             & accent                & 0.172 & 0.169 & & \\
             & accent + personal     & \textbf{0.159} & \textbf{0.157} & [$-$0.029, $-$0.002] & 8/10 \\
    \midrule
    small.en & none (stock)          & 0.261 & 0.194 & & \\
             & accent                & 0.134 & 0.132 & & \\
             & accent + personal     & \textbf{0.126} & \textbf{0.125} & [$-$0.012, $-$0.004] & 8/10 \\
    \bottomrule
    \multicolumn{6}{p{1.15\columnwidth}}{\footnotesize Personal: rank-8 LoRA,
    five minutes of the speaker's speech, eight passes, seed 1. The CI is of
    the raw WER change against the row the personal adapter was trained on
    (accent, or stock for ``personal only''); Better: speakers whose test WER
    fell. Clean: spoken punctuation removed from hypotheses.}
  \end{tabular}\end{adjustbox}
\end{table}

\begin{figure}[htbp]
  \centering
  \includegraphics[width=\columnwidth]{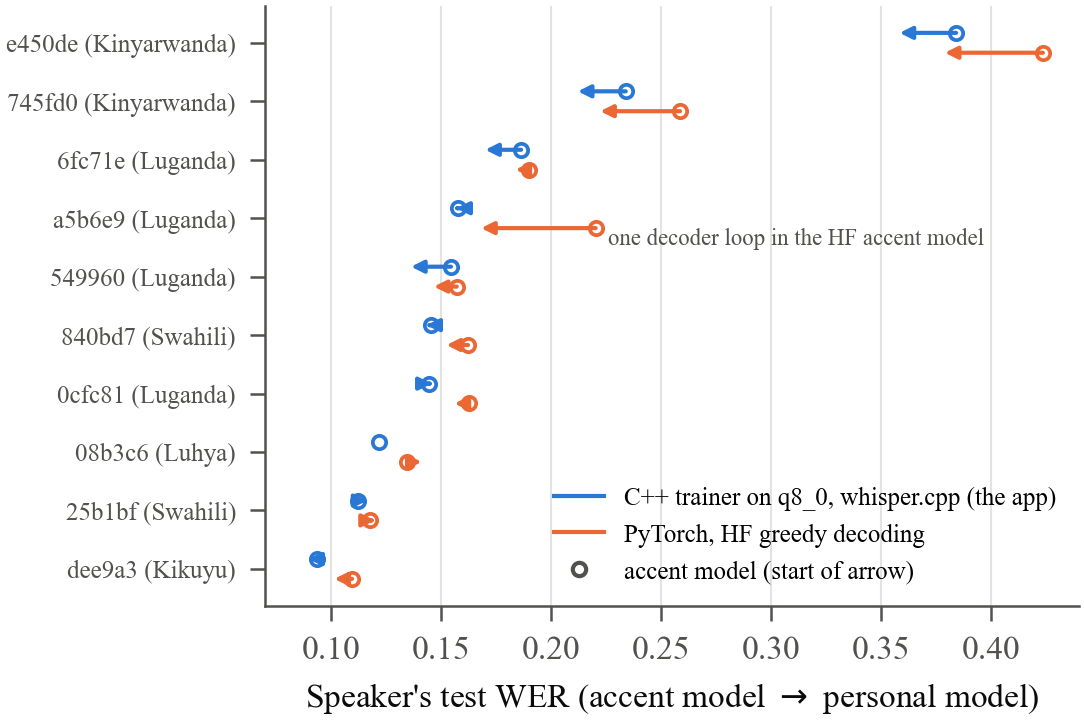}
  \caption{Per-speaker effect of five minutes of personal adaptation
  on base.en for the ten held-out speakers, sorted by their accent-model
  WER. Blue: the assistant's own trainer on q8\_0 with whisper.cpp
  decoding; orange: PyTorch with HF greedy decoding. Most speakers
  improve, the speakers with the highest error gain the most, and the
  largest difference between the two runtimes is one utterance on which
  the HF accent model falls into a decoder loop.}
  \label{fig:personal_speakers}
\end{figure}

\textit{Results.} Table~\ref{tab:personal} gives the main result and
Fig.~\ref{fig:personal_speakers} the effect on each speaker. Five
minutes of a speaker's own speech on top of the accent model lowers
base.en WER from 0.172 to 0.159 ($-$7.4\%, half of it from a single
utterance, see below) and small.en from 0.134 to
0.126 ($-$5.8\%), improving eight of ten speakers, with confidence
intervals below zero; with spoken punctuation removed the gains are
almost the same (0.169 to 0.157 and 0.132 to 0.125), so they are
acoustic, not the punctuation convention of Section~\ref{sec:data}. For
tiny.en the five-minute change is not significant (0.215 to 0.211, CI
includes zero; but see below); ten minutes gives 0.205. Trained on stock base.en instead of the accent
model, the same five minutes lowers WER from 0.329 to 0.202 and cleaned
WER from 0.259 to 0.195 for all ten speakers, which is most of what the
accent adapter achieves with 7,008 utterances from 62 speakers (0.172);
combining both is best. The gains are noisy: for base.en with ten
minutes and eight passes, three seeds gave $-$4.4\%, +0.1\% and
$-$0.2\%, and ten minutes was not reliably better than five.

\textit{Decoder loops.} About half of the base.en gain comes from one
utterance: in the HF runtime the accent model falls into a decoder loop
on it (97 errors on 27 reference words) and the personal model does not
(6 errors). Without that utterance, five minutes lower base.en WER from
0.164 to 0.159 ($-$3.4\%, CI [$-$0.010, $-$0.001]), which is also what
the app's own trainer and decoder give (below). small.en loops on none
of the test utterances. For tiny.en the personal model loops on one
utterance that the accent model gets right, which is why its interval
includes zero; without the two utterances on which either model loops,
it improves from 0.208 to 0.197 ($-$5.1\%, CI [$-$0.017, $-$0.003]). As
for the accent adapters (Section~\ref{sec:discussion}), single loops
move pooled WER by more than the effect being measured.

\textit{Gate.} With five minutes and eight passes, the twelve-sentence
check switched the personal model on for 5, 7 and 7 of ten speakers
(tiny, base, small) and for all ten on stock base.en. In each accent
setting it switched on one model that was worse on that speaker's test
set: by 0.002 and 0.007 WER for small.en and base.en, but by 0.069 for
one tiny.en speaker. It is conservative: it also turned down
models that would have helped, so the WER users would actually get
(personal where the gate says yes, accent model otherwise) is 0.167
for base.en and 0.126 for small.en. Twelve sentences are a small sample;
a larger check set would let more good models through.

\textit{On-device cost.} The trainer's gradients match PyTorch on the
same model and input: for tiny.en in f16 the loss agrees to $7\times10^{-5}$
and the gradients of all 96 adapter matrices to a median relative
difference of 0.16\% (cosine similarity $\geq$ 0.99997), the remainder
being f16 arithmetic. On the Galaxy S8+ with four threads, one pass over
eight utterances takes 128~s for tiny.en and 314~s for base.en (q8\_0),
with peak memory of 367 and 558~MiB. Enrolment with 52 sentences and
eight passes therefore takes about one and a half hours for tiny.en and
four to five hours for base.en on this phone, a job for an overnight
charge; on a 12-thread desktop CPU, base.en takes six minutes. The same
code runs inside the app: on the phone, a training pass in the app gave
the same loss as the command-line trainer (1.1667), and the personal
model loads in the app's recogniser.

\begin{figure}[htbp]
  \centering
  \includegraphics[width=\columnwidth]{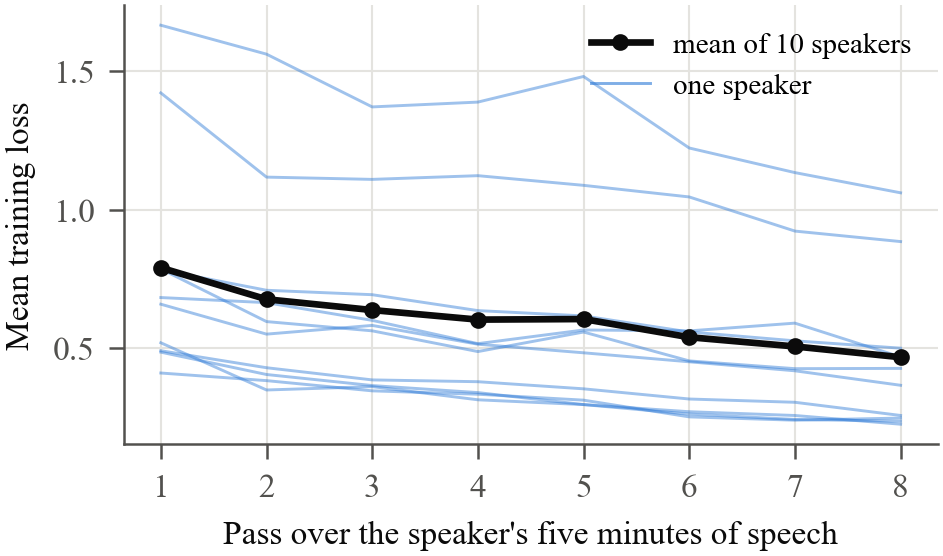}
  \caption{Training loss of the assistant's trainer over the eight
  passes through each held-out speaker's five minutes of speech (thin
  lines) and their mean (thick). The loss falls in every pass without
  diverging; speakers whose recordings the accent model already fits
  poorly start higher.}
  \label{fig:device_loss}
\end{figure}

\textit{Parity of the on-device trainer.} To check that the assistant's
own trainer reproduces this result, we repeated the base.en experiment
with the C++ trainer on a desktop CPU as the app runs it: on top of the
held-out accent model converted to whisper.cpp and quantised to q8\_0
(the format the app downloads), with the same five minutes and eight
passes, and decoding with whisper.cpp and \texttt{-nt} like the app.
Over the ten speakers, test WER fell from 0.152 to 0.147 ($-$3.4\%,
95\% CI of the change [$-$0.009, $-$0.001]), with seven of ten speakers
better; cleaned, from 0.149 to 0.145. The check switched the personal
model on for five speakers, one of them slightly worse (by 0.005 WER),
so the WER users would get is 0.148. The relative gain is half that of
Table~\ref{tab:personal}, and the difference is the decoder loop
described above: whisper.cpp's decoder does not loop on that utterance,
so there is nothing for the personal model to fix. Without it, PyTorch
gives the same $-$3.4\% as the C++ trainer. The absolute WERs are lower
than in the HF runtime because the runtime, the quantisation and the
decoding differ (Table~\ref{tab:phone_nt}). Training took 4 to 12
minutes per speaker (26 to 38 utterances, 12 threads).
Fig.~\ref{fig:device_loss} shows the training loss of the on-device
trainer over the eight passes for the ten speakers.

\subsection{A First Enrolment on the Phone}
\label{sec:first_user}

\begin{figure}[htbp]
  \centering
  \includegraphics[width=0.85\columnwidth]{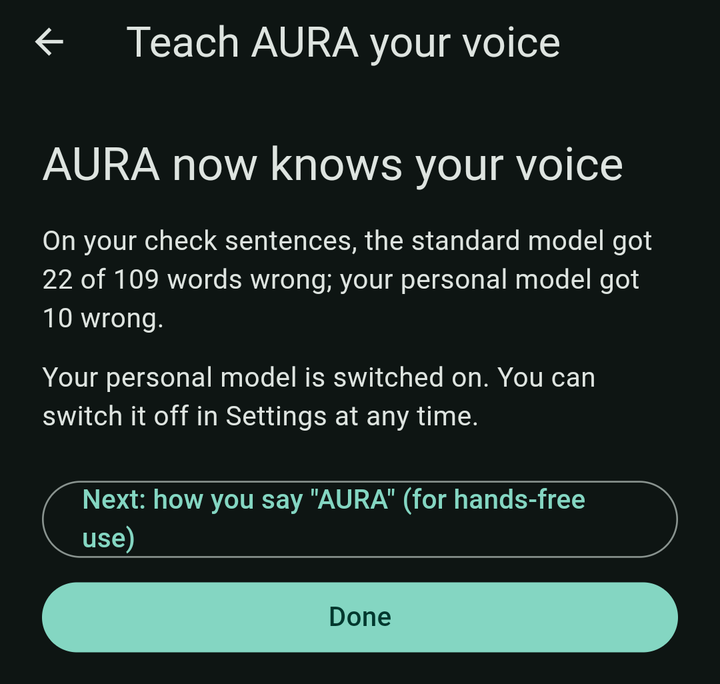}
  \caption{The result screen after the first on-device enrolment
  (Samsung Galaxy S8+, base.en q8\_0): on the twelve check sentences the
  standard model got 22 of 109 words wrong and the personal model 10,
  so the personal model was switched on. Screenshot of the released
  build.}
  \label{fig:app_result}
\end{figure}

The held-out experiments use AfriSpeech speakers reading clinical text.
To see the complete loop work for a real user, the author enrolled on the
Galaxy S8+ with the released application: 64 sentences of the enrolment
set read in a quiet room, base.en (q8\_0) as the model to adapt, eight
passes of on-device training in the background overnight (the
application estimated 254~min at the first pass), then the twelve check
sentences. On those sentences, 109 words in all, the accent model made 22
word errors (0.202) and the personal model 10 (0.092);
Fig.~\ref{fig:app_result} shows the result screen. The gate switched the
personal model on. This is one speaker, one session and a single
109-word sample, so it carries no confidence interval and shows that the
procedure works end to end, not how large the gain is in general. The
check sentences are drawn from the same four sentence types as the
training sentences (commands, times, names, everyday speech) and are read
by the speaker who enrolled; the gain is larger than the $-$3.4\% of
Table~\ref{tab:personal}, which was measured on a different kind of
text, and we do not claim the two are comparable.

\subsection{Wake-Word Detection}
\label{sec:wake_results}

\textit{Protocol.} False accepts are counted on held-out speech played
as one continuous stream: the East African AfriSpeech test split and
LibriSpeech test-clean (7.3 hours: 1.9 accented, 5.4 general), with
every detection a false accept and a 2~s refractory period after each.
Recall is measured on 1,542 synthetic ``AURA'' clips from voices and
speakers never used in training, clean and in babble at 10~dB SNR, and
the confusable rate on unseen confusable phrases. Thresholds are chosen
on validation speech only.

\begin{table}[htbp]
  \caption{Wake-Word Detector on Held-Out Speech}
  \label{tab:wake}
  \centering
  \renewcommand{\arraystretch}{1.15}
  \begin{adjustbox}{max width=\columnwidth}\begin{tabular}{lrrrrrrr}
    \toprule
    & & \multicolumn{3}{c}{\textbf{False accepts / h}} &
    \multicolumn{2}{c}{\textbf{Recall}} & \\
    \cmidrule(lr){3-5}\cmidrule(lr){6-7}
    \textbf{Training} & \textbf{Neg.} & \textbf{All} & \textbf{Accented} &
    \textbf{General} & \textbf{Clean} & \textbf{Babble} & \textbf{Conf.} \\
    \midrule
    Selected on training clips (1 seed) & 121 h & 1.10 & 2.13 & 0.74 & 0.906 & 0.797 & 0.036 \\
    Selected on held-out speakers       & 121 h & 0.64 & 1.42 & 0.37 & 0.896 & 0.769 & 0.038 \\
    \quad + other African accents       & 256 h & 0.78 & \textbf{0.53} & 0.86 & 0.891 & 0.767 & 0.035 \\
    \quad deployed seed                 & 256 h & 1.10 & 0.53 & 1.30 & 0.893 & 0.800 & 0.035 \\
    \bottomrule
    \multicolumn{8}{p{1.2\columnwidth}}{\footnotesize Rows 2--3: mean of
    three seeds; deployed: the seed with the best held-out recall on
    validation (threshold 0.973). Neg.: hours of negative speech (121~h:
    AfriSpeech East African train and LibriSpeech train-clean-100; 256~h
    adds 135~h of AfriSpeech's 58 other accents). Accented: AfriSpeech
    East African test (1.9 h); General: LibriSpeech test-clean (5.4 h).
    Babble: 10~dB SNR. Conf.: share of unseen confusable phrases accepted.}
  \end{tabular}\end{adjustbox}
\end{table}

\begin{figure}[htbp]
  \centering
  \includegraphics[width=\columnwidth]{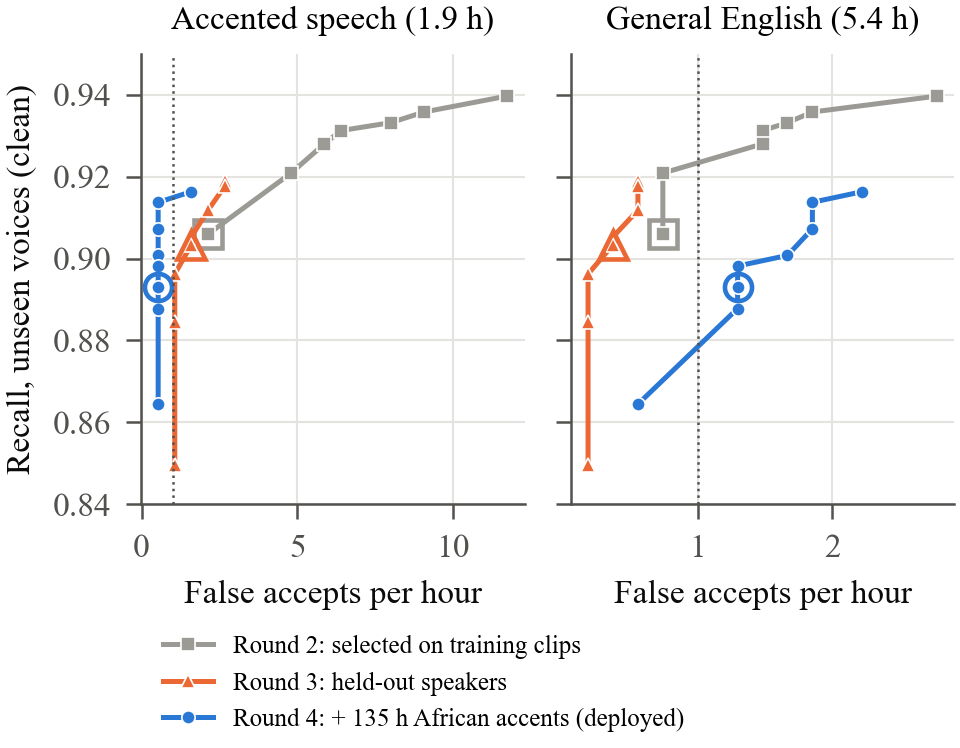}
  \caption{Recall on unseen synthetic voices against false accepts per
  hour on held-out speech, over the thresholds of each round's
  deployed model; the large marker is the threshold chosen on validation
  speech, and the dotted line is one false accept per hour. Selecting
  on held-out speakers moves the curve left (round 3); adding other
  African accents to the negatives moves the accented curve further left
  at the cost of general English (round 4, deployed).}
  \label{fig:wake_tradeoff}
\end{figure}

\begin{figure}[htbp]
  \centering
  \includegraphics[width=\columnwidth]{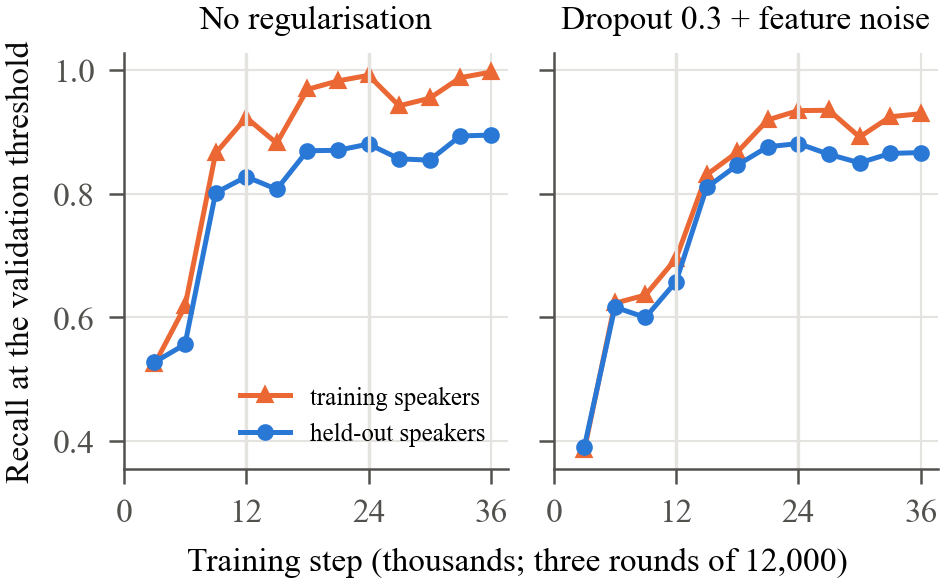}
  \caption{Recall at the validation false-accept target on the clips of
  the training speakers (orange) and of the 91 held-out speakers (blue)
  through the three training rounds, for the unregularised classifier
  (left) and with dropout and input noise (right). Without
  regularisation the gap between the two grows to about 0.10 while the
  training loss reaches zero; regularisation closes the gap but lowers
  held-out recall, so the checkpoint is selected on held-out speakers
  instead.}
  \label{fig:wake_overfit}
\end{figure}

\textit{Results.} A first detector, trained on 20 hours of negatives,
accepted all of its training negatives correctly but fired 10 to 20
times per hour on held-out speech at any threshold (9.9 at 0.99): its
scores were saturated at 0 or 1, so the threshold could not trade
recall for false accepts. With 121 hours of negatives and hard-negative
mining (Table~\ref{tab:wake}, first row, and
Fig.~\ref{fig:wake_tradeoff}) the rate fell to 1.1 per hour,
but the training loss still reached zero, and the checkpoint, chosen by
recall on training clips with a threshold search that stopped at 0.999,
was the most memorised one. Choosing on held-out training speakers with
an unrestricted threshold search (second row) acts as early stopping:
the kept checkpoint comes from early in the last round, the threshold
is no longer pinned at 0.999, and false accepts fall to 0.64 per hour
on average at the same recall. Dropout (0.3 or 0.5), Gaussian noise on
the input embeddings and stronger weight decay removed the signs of
memorisation (non-zero training loss, smaller gap between training and
held-out recall) but did not generalise better: over three seeds each,
held-out recall at the validation false-accept target was 0.834 to
0.852, against $0.896\pm0.010$ without them. Accented speech still
triggered the detector four times as often as general English (1.42
against 0.37 per hour), and the negatives held only 21 hours of
African-accented speech against 100 of LibriSpeech. Adding 135 hours
of AfriSpeech's 58 other accents (West and Southern African; training
speakers only, with 20 recordings identical to East African dev or test
recordings removed) cut accented false accepts to 0.53 per hour for
every seed, at the same recall, while general-English false accepts
rose from 0.37 to 0.86 per hour as LibriSpeech's share of the negatives
fell from 83\% to 39\%. For an assistant aimed at East African users
we deploy this detector. Its remaining false accepts are mostly on
words that sound like the name: ``Zora'', ``horror'', ``horrible'',
``sorrow''. These rates rest on few events (0.53 per hour is one false
accept in 1.9 hours), and the three seeds of the same recipe ranged
from 0.55 to 1.10 per hour overall. The C++ detector reproduces
openWakeWord's features and the classifier to within $4\times10^{-7}$
over 97~s of speech. On the Galaxy S8+ it uses 15\% of one core on continuous speech
and 1.1\% in a quiet room with three short bursts of speech, where the
energy gate ran the embedding network on 235 of 7,500 steps.
Fig.~\ref{fig:wake_overfit} shows the memorisation directly.

\section{Discussion}
\label{sec:discussion}

\subsection{Why Scaling Down Helps}

Table~\ref{tab:sweep} separates three effects of the adapter. First,
it learns the dataset's convention of not transcribing spoken
punctuation: the raw-minus-clean gap falls from 0.071 for the stock
model to 0.009 at $s{=}0.25$ and is essentially gone by $s{=}0.5$. This
accounts for 0.069 of small.en's 0.122 raw improvement at $s{=}0.5$
(seed 1234), so a little over half of the raw gain is a reference convention,
which a user dictating a reminder does not benefit from. Second, it
improves recognition of the accent itself: cleaned WER falls from 0.208
to 0.155 at $s{=}0.5$, a 25\% relative reduction, with substitutions
down from 1,553 to 1,296 and non-punctuation insertions from 804 to 427.
Third, between $s{=}0.75$ and $s{=}1$ cleaned accented WER barely moves
once the single loop utterance is removed (0.150 vs 0.156), while
LibriSpeech WER rises from 0.044 to 0.054. The second half of the
update therefore adds little for accented English, costs general
English, and makes decoder loops more likely (two of three seeds loop
at $s{=}1$, none at $s{=}0.5$). Raw WER on AfriSpeech overstates the
benefit to users; we recommend reporting cleaned WER for any model
trained on AfriSpeech.

\subsection{Small Models Are Viable}

Adaptation gains about one model size, and on a low-end phone one
model size decides whether the assistant is usable. On the 2017 phone
(Table~\ref{tab:phone}) only tiny.en runs faster than real time,
base.en needs 1.1 times the audio duration at best, and small.en four
times. The adapted tiny.en in q5\_1 is more accurate than stock base.en
in the same format (0.266 against 0.295 cleaned WER) at half its
latency (5.5 against 11.5~s) and two-thirds of its memory, and the
adapted base.en (0.183) comes close to the adapted small.en (0.159) at
a third of its latency. With the assistant's \texttt{-nt} decoding
(Table~\ref{tab:phone_nt}) the picture is the same: the adapted tiny.en
is more accurate than stock base.en (0.230 against 0.272) at half its
latency, and the adapted base.en matches stock small.en at under a
third of its latency. On such phones the adapter thus gives the model
the assistant can afford the accuracy of the next size up. The
remaining obstacle is the fixed 30~s encoder window, which sets a floor
of several seconds even for short commands.

\subsection{Accent Data or the User's Own Voice?}

Five minutes of one speaker's reading take stock base.en from 0.329 to
0.202 WER (cleaned 0.259 to 0.195), for every one of ten speakers;
17 hours from 62 other East African speakers take it to 0.172. The
user's own voice is thus worth most of an accent corpus, which matters
for the many African accents that have no corpus at all: an assistant
that enrols its user can adapt without one. When an accent model
exists, personal adaptation still helps, but much less (3.4\% relative
for base.en once a single decoder loop is set aside), as the two
overlap. This agrees with Shor et al.~\cite{shor2019}, who also
found most of the personal gain within about five minutes. The small
model gains least in absolute terms and tiny.en's personal model is the
least stable; with the phone's training cost (Section~\ref{sec:personal_results}),
base.en on a recent phone or a PC is the setting where enrolment pays
most.

\subsection{Limitations}

AfriSpeech-200 is read clinical and general text, while an assistant
hears short spontaneous commands, so WER on AfriSpeech does not show
how often the assistant sets the right reminder. Several accents have one to four test
speakers, so per-accent results are anecdotal for them. Swahili-group
speakers dominate both training and test. The strength $s$ was fixed
rather than tuned per model, and LibriSpeech, our only general-English
set, is read audiobook speech by mostly North American speakers. The
replay comparison uses a single seed. The personal results come from
ten speakers reading AfriSpeech's clinical and general sentences, not
the assistant's enrolment sentences or commands, and they vary with
the seed; the twelve-sentence check is a small sample and, for one
tiny.en speaker, switched on a worse model. Personal training on a
2017 phone takes one and a half hours for tiny.en and four to five for
base.en. The wake-word detector is trained and its recall measured on
synthetic voices only; its false accepts are measured on read speech,
not on the everyday sound of a room, rest on few events, and rose on
general English when accented negatives were added; the on-device
verifier has not yet been evaluated.
All recognition results in this paper are measured on recorded files,
not through the live microphone of the assistant, and the first
hands-on use of the Windows application showed why that gap matters:
its push-to-talk button began recording only after a half-second
long-press gesture, so the first words of every spoken request were
lost (``Remind me to set an alarm'' was recognised as ``To sit and
alarm''), and the uncertainty gate rightly refused to schedule from
the resulting low-confidence transcripts. We fixed the button to
record from the moment it is pressed, and also found and fixed lists
that did not refresh between screens and an Android default that
backed up recordings to the user's cloud account; the end-to-end
accuracy of live speech, and of the assistant's commands, remains to be
measured with real users (Section~\ref{sec:future}).
AfriSpeech-200's licence (CC BY-NC-SA 4.0) restricts the adapters to
non-commercial use. Ugandan English in particular is thinly covered.
The only Ugandan accent in the test split is Luganda, with 44
utterances from 11 speakers. Training has 528 Luganda utterances from
six speakers, plus 242 from two speakers who report Luganda together
with other languages, and 63 Ateso utterances from a single speaker.
Among the East African accent labels, Luganda and Ateso are the only
languages spoken mainly in Uganda. Our Luganda results therefore cover
one of Uganda's many first languages, recorded reading text.

\subsection{Future Work}
\label{sec:future}

The next step is data from Ugandan speakers themselves. We plan to
record five to ten consenting speakers of Ugandan English with
different first languages, in two or three sessions each on different
days, enrolling with the assistant's voice setup and speaking free-form
reminder and alarm commands, including names and Ugandan places. With
session-disjoint splits this tests personal adaptation where it is
meant to work: the accent adapter of this paper, the personal adapter
trained on the phone, and a vocabulary and correction layer (a decoding
prompt built from the user's vocabulary and correction rules the user
has approved), each decided by the gate. The same recordings support an
assistant-level evaluation that WER cannot replace: the rate of
correctly executed commands, of wrong actions, and of confirmation
requests, with and without uncertainty gating. On the training side,
adapting only the upper encoder layers or encoding only the audio's
real length would cut the phone's training time, and continued training
on recordings the user corrects would let the personal model follow the
user over time.

Recording people requires an ethics process that this paper did not
need, since it uses only a public dataset. Before recruitment we will
seek review by a university research ethics committee and, where
required, national research approval, and obtain written informed
consent that separates use for evaluation from use for training. The
assistant already keeps audio only with explicit consent, stores it on
the device, deletes recordings that are not needed for training, and
lets the user withdraw consent, which deletes the training data; the
training pipeline checks consent again before using any recording.
Further directions are speaker-level rather than utterance-level
confidence intervals for accent results, shorter encoder windows for
short commands on low-end phones, and a full fine-tune of small.en as
an upper reference for the adapters.

\section{Conclusion}
\label{sec:conclusion}

Low-rank adapters make small Whisper models usable for East African
accented English: whisper-small.en reaches 0.153 WER from 0.279, ahead
of a full fine-tune of a model three times its size, and the adapted
whisper-base.en matches stock whisper-small.en once spoken punctuation
is removed. Full-strength adapters forget general
English, but halving the update before merging removes the forgetting
and improves accented accuracy, with no training cost, and beats replay.
Careful evaluation matters as much as the method: duplicated recordings
across splits, read-aloud punctuation and single-speaker accents all
change what the numbers mean, and a promotion gate that checks for
leakage, significance, subgroup regressions and forgetting is a
practical safeguard for adapting models on users' devices. The merged
adapters run unchanged in whisper.cpp, survive quantisation and add no
latency. On a 2017 phone, where only tiny.en runs faster than real time,
the adapted tiny.en is more accurate than stock base.en, so adaptation
brings the accuracy of the next model size to the hardware that needs
it most. Adaptation need not stop at the accent: an assistant that
enrols its user from five minutes of reading and trains on the phone
improves on the accent model for most speakers, and without any accent
model gains almost as much as one. Evaluating this with Ugandan users
and their own commands is the next step.

\appendices
\section{Duplicated Recordings in the East African Subset}
\label{app:dups}

Table~\ref{tab:dups} lists the four recordings that occur in two
official splits. Ids are AfriSpeech audio ids; speaker ids are shortened
to their first eight hexadecimal digits.

\begin{table}[htbp]
  \caption{Recordings Present in Two Splits}
  \label{tab:dups}
  \centering
  \footnotesize
  \renewcommand{\arraystretch}{1.15}
  \begin{adjustbox}{max width=\columnwidth}\begin{tabular}{llll}
    \toprule
    \textbf{Audio id (prefix)} & \textbf{Splits} & \textbf{Speakers} &
    \textbf{Accents} \\
    \midrule
    d5b8d13a & train / test & 4eee0952 / a29b860e & Kiswahili / Luo \\
    e91f5101 & train / test & 92f6a424 / 3247a43d & Meru / Swahili \\
    7ce32977 & train / test & 2679b966 / 9d8db954 & Swahili / Luganda \\
    52d7ef71 & train / dev  & 3ae399f9 / ec1ecbcd & Luganda / Swahili \\
    \bottomrule
  \end{tabular}\end{adjustbox}
\end{table}

\section*{Data and Code Availability}
The assistant is released as free applications for Android and Windows
at \url{https://josephwalusimbi-eng.github.io/AURA-app/}. The source code
(training, benchmark, promotion gate, rescoring, the phone benchmark,
the on-device trainer, the wake-word detector and the application) is
available from the author on request. The adapters, merged GGML models and derived
manifests (utterance ids of the subset, deduplication list, phone test
subset) are adaptations of AfriSpeech-200 and are released under CC
BY-NC-SA 4.0 at
\url{https://huggingface.co/Walusimbi/whisper-afrispeech-east-africa};
its \texttt{personal-experiment} folder holds the accent adapters
trained without the ten held-out speakers, the speaker splits and the
per-speaker results of Section~\ref{sec:personal_results}. Personal
models of individual AfriSpeech speakers are not released, since they
model real people's voices. The wake-word classifier, in the
assistant's model format and in ONNX, with its evaluation report, is at
\url{https://huggingface.co/Walusimbi/aura-wakeword} under CC BY-NC-SA
4.0, as it was trained on AfriSpeech-200 speech. We publish utterance
ids and hashes rather than re-hosting audio.
Table~\ref{tab:releases} lists every released artefact, its licence and
the paper's section that reports on it.

\begin{table}[htbp]
  \caption{Released Artefacts}
  \label{tab:releases}
  \centering
  \renewcommand{\arraystretch}{1.15}
  \begin{adjustbox}{max width=\columnwidth}\begin{tabular}{p{2.5cm}p{3.4cm}p{1.7cm}l}
    \toprule
    \textbf{Artefact} & \textbf{Location} & \textbf{Licence} &
    \textbf{Section} \\
    \midrule
    LoRA adapters and merged GGML models (tiny, base, small; f16, q8\_0,
      q5\_1), utterance ids, phone subset
      & huggingface.co/ Walusimbi/ whisper-afrispeech-east-africa
      & CC BY-NC-SA 4.0 & \ref{sec:experiments} \\
    Personal-adaptation experiment: held-out accent adapters, speaker
      splits, PyTorch and C++ trainer results
      & same repository, folder personal-experiment/
      & CC BY-NC-SA 4.0 & \ref{sec:personal_results} \\
    Wake-word classifier (assistant format, ONNX, weights) and its
      evaluation report
      & huggingface.co/ Walusimbi/ aura-wakeword & CC BY-NC-SA 4.0
      & \ref{sec:wake_results} \\
    Android application (signed APK, arm64) and Windows application
      (portable ZIP, x64), version 0.1.1, with SHA-256 checksums
      & github.com/ JosephWalusimbi-eng/ AURA-app/releases/ tag/v0.1.1
      & Free to use & \ref{sec:deploy} \\
    Project website and privacy policy
      & josephwalusimbi-eng. github.io/AURA-app & --- & \ref{sec:deploy} \\
    \bottomrule
  \end{tabular}\end{adjustbox}
\end{table}

\section*{Acknowledgment}
The author thanks Intron Health and the AfriSpeech-200 contributors for
releasing the dataset, which is used here for research under its
CC BY-NC-SA 4.0 licence and terms; no attempt was made to identify its
speakers. The author also thanks the School of Engineering, Soroti
University, for the GPU workstation on which the adapters were trained
and evaluated.

\section*{Competing Interests}
J.~Walusimbi is the founder and a director of Arapai Technologies
International Limited, a technology company based in Uganda, which
develops the AURA assistant described in this paper.
The adapters trained on AfriSpeech-200 are restricted to non-commercial
use by the dataset's licence.

\section*{Funding}
No funding was received for this work.


\end{document}